\documentclass[10pt,twocolumn,letterpaper]{article}

\usepackage[pagenumbers]{cvpr}
\newsavebox{\tablebox}
\newcommand{\fittable}[2]{%
  \begingroup
  \small
  \setlength{\tabcolsep}{4pt}%
  \sbox{\tablebox}{#2}%
  \ifdim\wd\tablebox>#1\relax
    \resizebox{#1}{!}{\usebox{\tablebox}}%
  \else
    \usebox{\tablebox}%
  \fi
  \endgroup
}

\definecolor{cvprblue}{rgb}{0.21,0.49,0.74}
\usepackage[pagebackref,breaklinks,colorlinks,allcolors=cvprblue]{hyperref}
\usepackage{multirow}

\def\confName{CVPR}
\def\confYear{2027}

\title{Watch Continuously, Answer Selectively: Gating VLMs for Proactive Streaming Video Understanding}

\author{Pan Wang$^{1,2*}$ \quad Rohan Sarkar$^{2}$ \quad Lipeng Ke$^{2}$ \quad Abhishek Sharma$^{2}$ \quad Debashish Pal$^{2}$\\
Nataraj Jammalamadaka$^{2}$ \quad Huajun Ying$^{2}$ \quad Sankar Venkataraman$^{2}$ \quad Jingtong Hu$^{1}$\\[4pt]
$^{1}$University of Pittsburgh \qquad $^{2}$Amazon
}

\begin{document}
\maketitle
{\renewcommand{\thefootnote}{\fnsymbol{footnote}}\footnotetext[1]{Corresponding author: \texttt{pan.wang@pitt.edu}}}
\begin{abstract}
Proactive streaming video understanding requires not only recognizing what is happening, but also deciding when the accumulated visual context is sufficient to answer a standing query.
This is challenging because responding too early leads to unsupported predictions, responding too late loses proactivity, and repetitive answering when nothing has changed wastes computation under a bounded streaming context. To ameliorate this, we introduce \textbf{StreamingWAS}, a training-free framework that leverages frozen vision-language models with a hierarchical memory system to accumulate visual context by explicitly selecting what information to retain over time, combined with a lightweight gating mechanism that determines the optimal moment to answer queries.
We further propose the \textbf{Proactive Answering Score (PAS)}, which jointly evaluates answer correctness and response timing.
Across multiple proactive streaming benchmarks and frozen VLM backbones, StreamingWAS can improve proactive answering quality over existing streaming baselines while reducing the amount of visual input processed and redundant decoder invocations by the model.
These results show that explicit response control provides a simple and generic way to improve both the correctness and timeliness of proactive video understanding without additional training. Our project is available at \url{https://pwang322.github.io/StreamingWAS/}.
\end{abstract}

\begin{figure}[!t]
    \centering
    \includegraphics[width=\columnwidth]{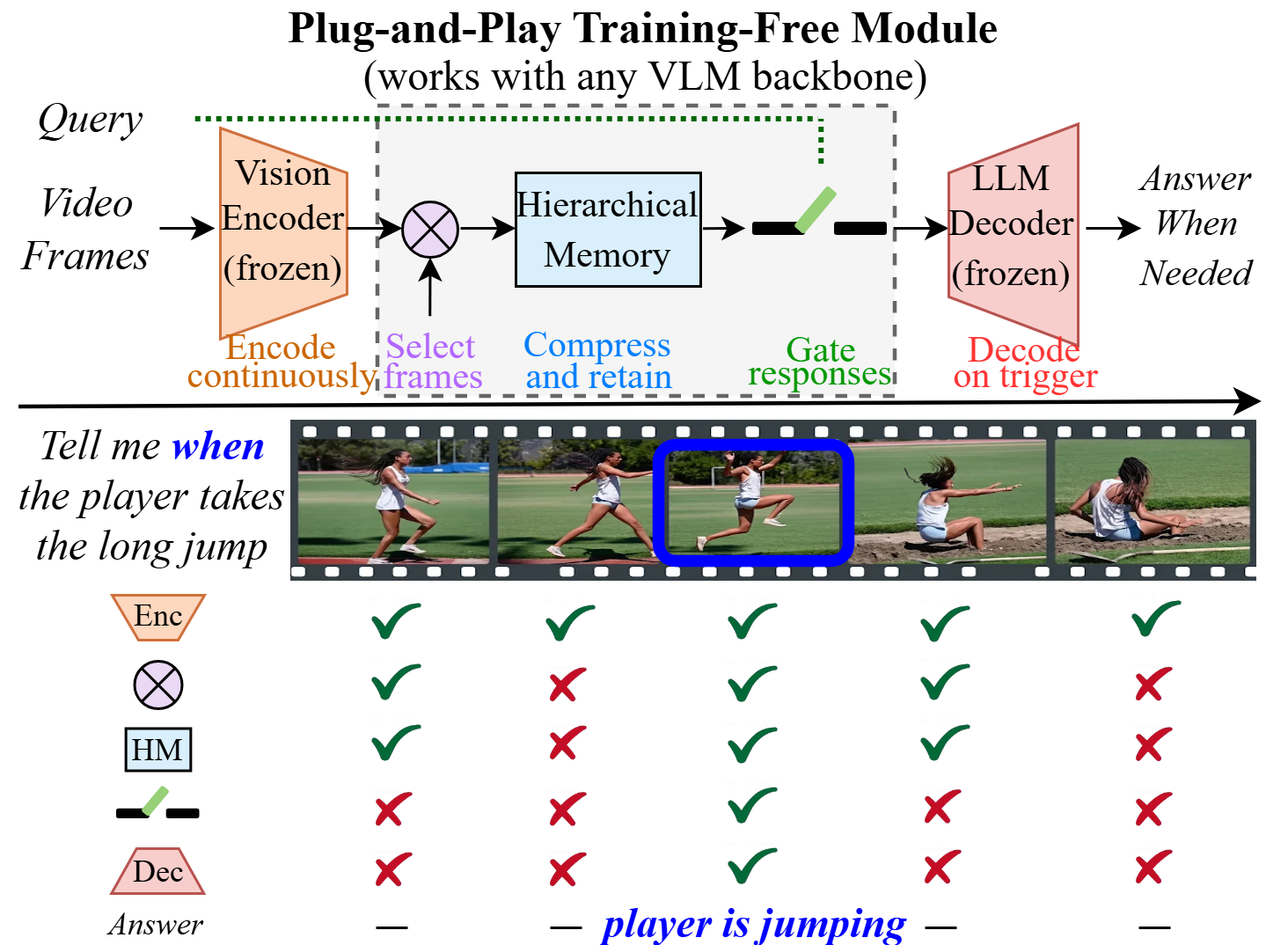}
    \caption{\textbf{Watch continuously, answer selectively.}
    Conceptual illustration: repeated decoding can produce premature or redundant responses.
    StreamingWAS maintains visual evidence continuously and controls when to commit an answer.}
    \label{fig:teaser}
\end{figure}

\section{Introduction}
\label{sec:intro}

Vision-language models (VLMs) have advanced image and video understanding~\cite{bai2025qwen25vl,zhu2025internvl3,li2025llavaonevision,zhang2026streamscout,zhang2026morse,li2025industrynav,song-etal-2026-figex2}, yet conventional video question answering typically assumes that the relevant clip is already available when the query is asked. In proactive streaming video understanding, the query may precede the event of interest, requiring the model to decide when the observed prefix provides sufficient evidence to respond~\cite{niu2025ovobench,lin2024streamingbench}.
 This presents two interrelated challenges: maintaining evolving visual evidence as the video stream progresses within a bounded context, and determining when the visual evidence relevant to the query is sufficient to justify a response. Premature answers are speculative, while delayed responses compromise timeliness. Additionally, repeated redundant responses—whether irrelevant to the query or semantically unchanged—waste computational resources. An effective system must therefore determine both {\em what to process} and {\em when to respond}.

Existing work addresses these challenges through streaming representations and interaction control.
FluxMem~\cite{xie2026fluxmem} and related streaming models maintain compact video histories through memory organization and compression~\cite{song2024moviechat,he2024malmm,qian2024videostreaming,wang2025videollamb,xu2026streamingvlm}.
Response timing is also an explicit objective~\cite{ding2025streammind,wang2025streambridge,yang2025livestar,fu2025vispeak}: Dispider~\cite{qian2025dispider} uses a decision module to trigger interactions, while Em-Garde~\cite{zheng2026emgarde} relies on instruction-guided proposal matching.
While these methods advance memory efficiency and response control, an important question remains: how can a frozen VLM determine when to invoke its decoder directly from the query relevance and evolution of accumulated visual evidence, without additional training?

Our central idea is to \emph{watch continuously and answer selectively}: maintain visual evidence as the stream evolves, while treating answer commitment as an explicit, query-conditioned decision (Fig.~\ref{fig:teaser}).
We realize this idea through \textbf{StreamingWAS}, a training-free inference framework built around a frozen VLM.
To maintain visual context efficiently, temporal selection retains visually novel frames, while hierarchical evidence memory preserves recent frame tokens alongside progressively compressed historical summaries within a bounded context.
To determine when to respond, a lightweight controller measures query relevance through query--memory similarity and evidence change relative to the previous commitment.
Together, these signals guide selective decoder invocation based on the accumulated visual evidence.
In this way, StreamingWAS shifts proactive streaming video understanding from repeated prediction toward evidence-guided response commitment.

This perspective also changes how proactive streaming systems should be evaluated: success is not merely producing a correct answer near an event, but committing to it at the right time.
We therefore introduce the \textbf{Proactive Answering Score (PAS)}, which explicitly attributes predictions to their commitment and jointly captures correctness, timeliness, and redundant responding. PAS@1 scores the first committed response to each query, PAS@m averages the timing weights over all matching responses, and out-of-boundary (OOB) and repetition diagnostics (OVER) expose failures that these scores alone can miss (Sec.~\ref{sec:pas}).

Across three proactive streaming benchmarks and three frozen VLMs, StreamingWAS consistently improves proactive answering while substantially reducing visual-token cost and redundant LLM decoder invocations, showing that effective proactive understanding depends not only on what a model sees, but also on when it chooses to speak.
Our contributions are threefold:
\begin{itemize}
    \item We propose {\bf StreamingWAS}, a training-free framework for proactive streaming video understanding that selectively stores visually {\em novel} frames into a bounded hierarchical memory, and invokes decoding  {\em only} when accumulated evidence is both query-relevant and sufficiently new—reducing visual tokens and redundant repetitive decoder calls.
    \item We introduce {\bf PAS}, a timing-aware metric with explicit response-to-event attribution that jointly scores correctness and timeliness, complemented by diagnostics that measure mistimed and redundant repeated responses. 
    \item We evaluate our method on three proactive benchmarks across three frozen VLMs, establishing favorable quality–cost trade-offs and backbone-agnostic applicability.
\end{itemize}

\section{Related Work}
\label{sec:related}

\paragraph{Streaming Video LLMs and Memory.}
Vision-language models (VLMs) have demonstrated strong performance in offline video understanding~\cite{bai2025qwen25vl,zhu2025internvl3,li2025llavaonevision,fu2025videomme,wang2026models,yang2026videodetective}.
Extending these models to streaming videos introduces the challenge of maintaining long-term visual context under limited memory and computation.
Early approaches explored memory-augmented architectures and recurrent mechanisms to preserve information across incoming frames~\cite{he2024malmm,qian2024videostreaming,wang2025videollamb,huang2025videochatonline,xu2026streamingvlm}.
More recently, training-free methods have investigated visual token compression and key--value cache management to support long-term video understanding with frozen backbones~\cite{song2024moviechat,di2025rekv,xiong2025streamchat,xie2026fluxmem}.
Complementary techniques, including token pruning and keyframe selection, reduce the computational cost of visual processing~\cite{chen2024fastv,yao2025timechatonline,tang2025aks}.
While these advances focus on efficient visual context management, retaining relevant evidence alone does not determine when to answer a standing query.
In contrast, StreamingWAS integrates causal temporal selection and hierarchical evidence memory with evidence-guided response control, enabling frozen VLMs to maintain bounded context and decide when to invoke decoding without additional training.

\paragraph{Proactive Response Control.}
Deciding when to respond is central to proactive streaming
benchmarks~\cite{lin2024streamingbench,niu2025ovobench,wang2025omnimmi,wang2025proactivevideoqa,li2026ipibench}.
Existing approaches fall into three categories.
The first learns response timing through response heads,
interleaved formats, or streaming objectives~\cite{wang2025mmduet,wang2026mmduet2,wang2025streambridge,yang2025livestar,fu2025vispeak,zhang2025eyeswideopen,yao2025timechatonline}.
StreamReady~\cite{azad2026streamready}
learns answer readiness over hierarchical visual memory
and introduces the Answer Readiness Score (ARS) for
timing evaluation.
Unlike ARS, our Proactive Answering Score (PAS)
distinguishes first attributed responses
from multiple matching responses through PAS@1 and
PAS@m, complemented by OOB and OVER diagnostics
for mistimed and redundant responses.
The second employs separate trained or prompted
decision modules to determine when generation should
be triggered~\cite{qian2025dispider,li2025lionfs,ding2025streammind,zhang2026streamscout}.
The third, Em-Garde~\cite{zheng2026emgarde},
combines a trained instruction parser with
embedding-based matching, making triggering
dependent on proposal coverage.
Online action and event boundary detection identify
temporal changes without standing queries~\cite{degeest2016online,shou2021gebd},
while IPI-Agent~\cite{li2026ipibench} explores
training-free gating for multi-turn agents.
Unlike previous methods, StreamingWAS
directly evaluates query relevance and evidence change
from bounded hierarchical memory using frozen
embeddings.
This enables training-free selective commitment
grounded in accumulated visual evidence, without
training additional decision modules.

\begin{figure*}[t]
    \centering
    \includegraphics[width=\textwidth]{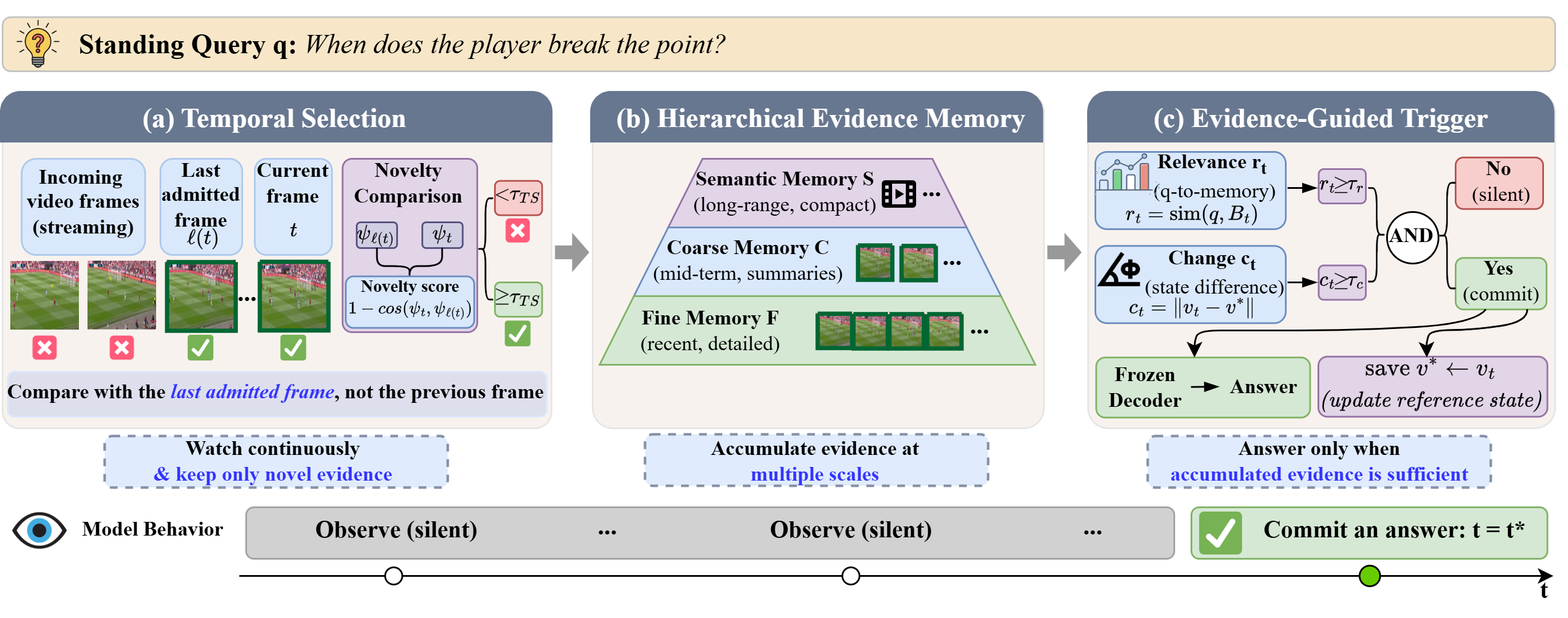}
\caption{\textbf{The framework of StreamingWAS.}
Given a standing query $q$, the model continuously processes incoming video frames while selectively committing answers.
\textbf{(a) Temporal selection} compares each incoming frame with the last admitted frame $\ell(t)$, retaining frames whose visual novelty reaches $\tau_{\mathrm{TS}}$.
\textbf{(b) Hierarchical evidence memory} organizes admitted evidence at three scales: fine memory $F$ preserves recent frame tokens, while coarse memory $C$ and semantic memory $S$ retain progressively compressed historical evidence.
\textbf{(c) Evidence-guided trigger} evaluates query relevance $r_t$ and state change $c_t$ relative to the previous commitment, invoking the frozen decoder and updating the reference state only when accumulated evidence is sufficient (both thresholds are met).
\textbf{Bottom:} The model continuously observes, remains silent between commitments, and selectively answers at $t^\star$.}

    \label{fig:framework}
\end{figure*}

\section{StreamingWAS}
\label{sec:method}

StreamingWAS is built on a simple principle: a VLM should continuously accumulate visual evidence without invoking its decoder at every step, committing to an answer only when the observed evidence warrants a response.
As illustrated in Fig.~\ref{fig:framework}, temporal selection (TS) filters redundant frames, while hierarchical evidence memory organizes retained visual tokens across fine ($F$), coarse ($C$), and semantic ($S$) scales within a bounded context.
An evidence-guided trigger then evaluates query relevance and visual state change relative to the previous commitment, using both signals to determine when the frozen decoder should respond.
The entire framework operates without additional training, with a shared controller across tasks and query-specific lifecycle management for single-answer and repeated-event monitoring.

\subsection{Streaming Formulation}
\label{sec:formulation}

Let $X=(x_1,\ldots,x_T)$ denote a stream of $T$ sampled video frames, where $x_t$ arrives at step $t$, and let $q$ be a standing query activated at $t_q$.
The frozen encoder--projector $E_\theta$ produces visual tokens $Z_t=E_\theta(x_t)\in\mathbb R^{P_t\times d}$, where $\theta$ denotes frozen encoder model parameters, $P_t$ is the number of visual tokens, and $d$ is the decoder embedding dimension.
The memory state $\mathcal M_t$ stores retained visual evidence and its statistics, while a separate query state tracks whether $q$ is active and the evidence at its previous commitment.

After processing each frame, we construct the visual readout $B_t=\mathcal R(\mathcal M_t^{-})$, where $\mathcal M_t^{-}$ denotes the updated memory before commitment-triggered consolidation and $\mathcal R$ is the token-assembly operator (Sec.~\ref{sec:hm}).
The output $y_t$ and first commitment step $t^\star$ are
\begin{equation}
 y_t=\begin{cases}
 D_\theta(q,B_t), & g_t=1,\\
 \varnothing, & g_t=0,
 \end{cases}
 \,
 t^\star=\inf\{t\geq t_q:g_t=1\},
\label{eq:commit}
\end{equation}
where $D_\theta$ is the frozen decoder, $g_t\in\{0,1\}$ indicates response commitment, and $\varnothing$ denotes silence. If no trigger occurs, $t^\star=\infty$.
All memory updates and commitment decisions depend only on $q$ and the observed prefix $X_{\leq t}=(x_1,\ldots,x_t)$, without access to future frames or event annotations.

\subsection{Temporal Selection}
\label{sec:ts}

Adjacent frames often contain similar evidence, so admitting every frame wastes context with redundant tokens.
TS reduces each encoded frame to a descriptor $\psi_t$ using its mean $\mu_t$ and token weights $\omega_{t,p}$.
Writing $Z_{t,p}$ for token $p$ of frame $t$ and $\|\cdot\|_2$ for the Euclidean norm, we compute
\begin{equation}
\begin{aligned}
 \mu_t&=P_t^{-1}\sum_{p=1}^{P_t}Z_{t,p},\\
 \omega_{t,p}&=\frac{\exp(\|Z_{t,p}-\mu_t\|_2)}
 {\sum_{r=1}^{P_t}\exp(\|Z_{t,r}-\mu_t\|_2)},\\
 \psi_t&=\sum_{p=1}^{P_t}\omega_{t,p}Z_{t,p},
\end{aligned}
\label{eq:saliency}
\end{equation}
where $p$ and $r$ index frame tokens.
The weights emphasize tokens that depart from the frame mean; they are a deterministic feature contrast, not learned attention or query-conditioned saliency.
Let $\ell(t)$ be the index of the last admitted frame before $t$, and $\tau_{\mathrm{TS}}$ the novelty threshold.
The binary admission decision $a_t$ is
\begin{equation}
 a_t=\mathbf 1[1-\cos(\psi_t,\psi_{\ell(t)})\geq\tau_{\mathrm{TS}}],
\label{eq:admission}
\end{equation}
where $\mathbf 1[\cdot]$ is one when its condition holds and zero otherwise, and $\cos(\cdot,\cdot)$ denotes the normalized dot product of two nonzero vectors.
The first frame is admitted unconditionally.
Each incoming frame is compared with the last admitted frame $\ell(t)$ rather than its immediate predecessor (Fig.~\ref{fig:framework}a): frames whose novelty falls below $\tau_{\mathrm{TS}}$ are skipped, and an admitted frame becomes the new reference, so changes accumulate relative to the last retained frame.
Admitted frames update memory and enable gate evaluation, while rejected frames skip both operations but still require visual encoding.

\subsection{Hierarchical Evidence Memory}
\label{sec:hm}

\begin{figure}[t]
    \centering
    \includegraphics[width=\columnwidth]{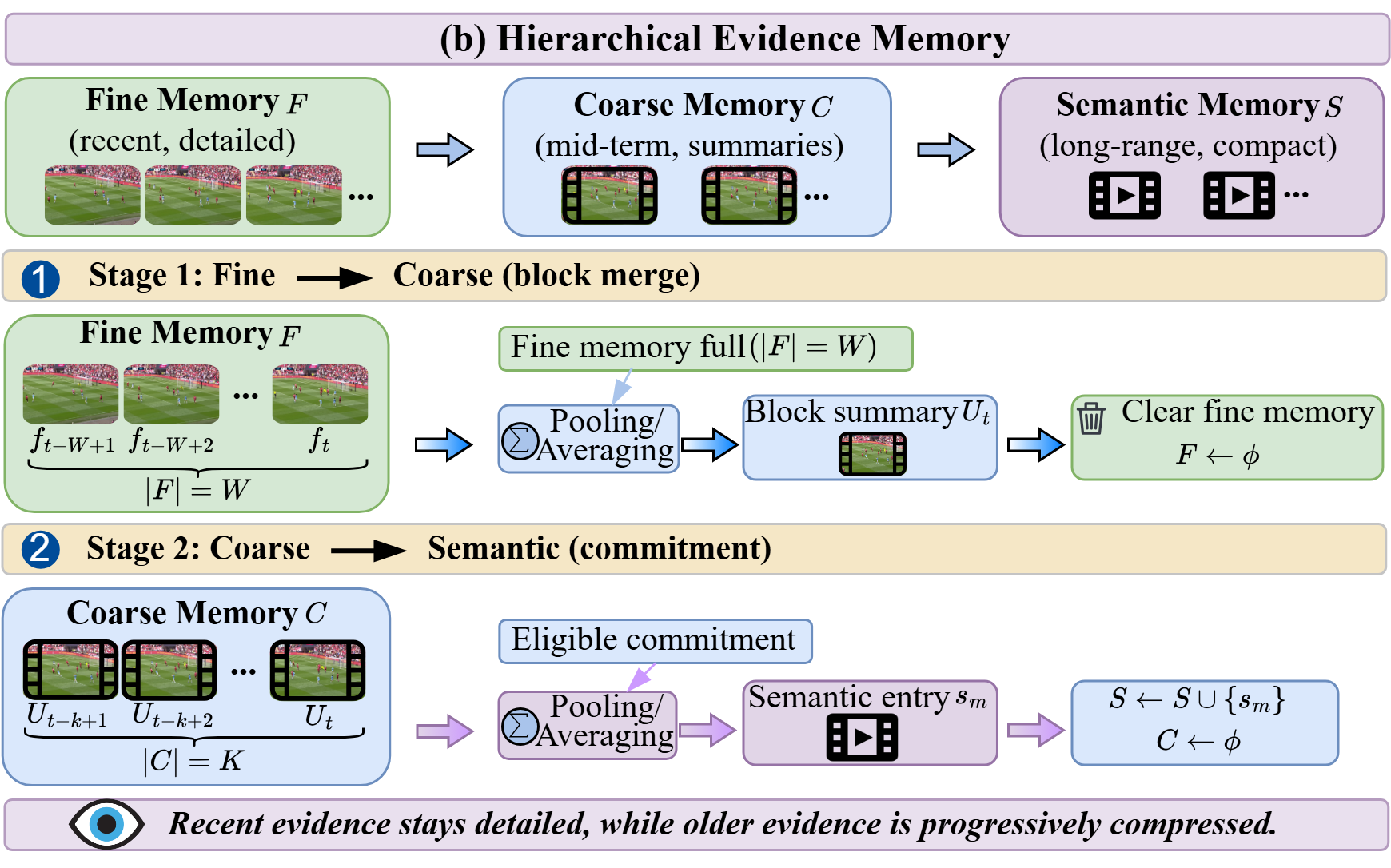}
    \caption{\textbf{Hierarchical evidence memory update.}
    Every $W$ admitted frames, fine memory is summarized into
    coarse memory and cleared; an eligible answer commitment
    further compresses a full coarse bank into semantic memory.}
    \label{fig:hm}
\end{figure}

We organize admitted visual tokens into three temporal resolutions
(Fig.~\ref{fig:framework}b): fine memory $F$ stores up to $W$
recent frame entries, coarse memory $C$ retains at most $K$
block summaries, and semantic memory $S$ maintains up to $L$
further-compressed summaries. As shown in Fig.~\ref{fig:hm},
a full fine buffer is summarized into $C$, whereas a full coarse
bank is consolidated into $S$ upon an eligible answer commitment,
as this indicates a semantic change has occurred.
Thus, recent evidence remains detailed while older evidence is
compressed within a bounded context for response control
(Sec.~\ref{sec:gate}).

\paragraph{Token pooling.}
For $V\in\mathbb R^{P\times d}$, the operator $\mathcal P_M$
reduces $P>M$ tokens to $M$ by averaging contiguous,
approximately equal-sized groups $G_j$:
\begin{equation}
\small
 [\mathcal P_M(V)]_j
 =\frac{1}{|G_j|}\sum_{p\in G_j}V_p,
 \qquad
 \mathcal N(z)=\frac{\bar r\,z}{\|z\|_2+\epsilon},
\label{eq:memory_pool}
\end{equation}
where $V_p$ is token $p$; $\mathcal N$ rescales token vectors
row-wise using the median token norm $\bar r$ of the first admitted
frame, with $\epsilon=10^{-6}$. If $P\le M$, pooling is the identity.

\paragraph{Fine memory.}
Let $\Vert$ concatenate entry sequences, $[\cdot]$ denote an entry,
and $\operatorname{tail}_N$ retain the newest $N$ entries.
An admitted frame appends $\mathcal N(Z_t)$ to $F$; a rejected frame
leaves it unchanged. Denote the post-admission buffer by
$\widehat F_t$ and set $\gamma_t=\mathbf 1[|\widehat F_t|=W]$.
When $\gamma_t=1$, the block is summarized and $F_t=[]$;
otherwise, $F_t=\widehat F_t$. Each block therefore contains
exactly $W$ admitted frames, regardless of elapsed video time.

\paragraph{Coarse memory.}
Let $V_{t,j}$ be frame entry $j$ in $\widehat F_t$,
$j=1,\ldots,W$. Pooling each entry to $M_c$ tokens
(assuming at least $M_c$ tokens per frame) and averaging yields
\begin{equation}
\small
 U_t=\mathcal N\!\left(\frac{1}{W}
       \sum_{j=1}^{W}\mathcal P_{M_c}(V_{t,j})\right).
\label{eq:block_summary}
\end{equation}
On block completion ($\gamma_t=1$), append $U_t$ to obtain
$\widehat C_t=\operatorname{tail}_K(C_{t-1}\Vert[U_t])$;
otherwise, $\widehat C_t=C_{t-1}$,
where $\widehat C_t$ denotes the coarse bank before
commitment-conditioned consolidation.

\paragraph{Semantic memory.}
Let $g_t\in\{0,1\}$ be the answer-commitment decision
(Eq.~\ref{eq:commit}), and let $M_s<M_c$ be the token budget
per semantic entry. A full coarse bank is consolidated only
on commitment:
\begin{equation}
\small
\begin{aligned}
 u_t&=g_t\,\mathbf 1[|\widehat C_t|=K],\\
 s_m&=[\mathcal N(\mathcal P_{M_s}(c))]_{c\in\widehat C_t},\\
 S_t&=\begin{cases}
 \operatorname{tail}_L(S_{t-1}\Vert s_m),&u_t=1,\\
 S_{t-1},&u_t=0.
 \end{cases}
\end{aligned}
\label{eq:semantic_update}
\end{equation}
where $s_m$ is the ordered sequence of individually compressed
coarse entries, computed only when $u_t=1$.
After consolidation, $C_t=[]$; otherwise, $C_t=\widehat C_t$.
Any incomplete fine block is preserved, and overflow at both
upper levels discards the oldest entries.

\paragraph{Readout and storage bound.}
Before consolidation, the readout $B_t$ concatenates
$S_{t-1}\Vert\widehat C_t\Vert F_t$ in temporal order; a completed
fine block is represented by its new coarse summary.
A budget $B_{\max}$ prioritizes recent fine entries, then the
newest older entries, preserving temporal order.
With $P_t\le P_{\max}$ tokens per frame,
\begin{equation}
\small
 |B_t|\leq\min\!\left\{B_{\max},
 (W-1)P_{\max}+KM_c+LM_s\right\}.
\label{eq:memory_budget}
\end{equation}
Indeed, $|F_t|\le W-1$, with at most $K$ coarse and $L$
semantic entries. For $(W,K,L,M_c,M_s,P_{\max})=
(8,32,16,16,8,256)$, this gives at most $2432$ tokens
before budget selection.

\subsection{Evidence-Guided Trigger}
\label{sec:sufficiency}
\label{sec:gate}

The trigger (Fig.~\ref{fig:framework}c) scores the current readout against the standing query and against the evidence at the previous commitment, without a decoder forward pass, and decodes only when both scores are sufficient.

\noindent\textbf{Step 1: Estimate relevance and state change.}
After memory ingestion, capture the pre-consolidation readout $B_t=(b_{t,1},\ldots,b_{t,N_t})$, containing $N_t$ visual tokens.
Let $q_i$ be query-token embedding $i$ from the frozen decoder, and $N_q$ the query-token count.
Relevance $r_t$ averages each query token's best visual match:
\begin{equation}
 r_t=\frac{1}{N_q}\sum_{i=1}^{N_q}
 \max_{1\leq j\leq N_t}\cos(q_i,b_{t,j}).
\label{eq:relevance}
\end{equation}
Let $v_t=N_t^{-1}\sum_{j=1}^{N_t}b_{t,j}$ be the memory mean and $v_\star$ its value saved at this query's last commitment.
State change measures departure from that reference:
\begin{equation}
 c_t=\begin{cases}
 1,&\text{before the first commitment},\\
 1-\cos(v_t,v_\star),&\text{otherwise}.
 \end{cases}
\label{eq:state_change}
\end{equation}
Both scores use embeddings without invoking the decoder.

\noindent\textbf{Step 2: Commit and update.}
The controller evaluates commitment only when a frame
is admitted, a query is active, and the memory readout
is valid.
Let $n_t$ count admitted steps with valid readouts,
and $n_0$ denote the warm-up count.
Given relevance and change thresholds $\tau_r$ and
$\tau_c$, the commitment decision is
\begin{equation}
g_t=\mathbf 1[n_t>n_0]\,
    \mathbf 1[r_t\geq\tau_r]\,
    \mathbf 1[c_t\geq\tau_c].
\label{eq:gate}
\end{equation}
For all other steps, $g_t=0$.
On commitment, we save $v_\star\leftarrow v_t$,
perform eligible semantic consolidation, and decode
once using the captured $B_t$; otherwise, the model
remains silent.
Single-answer queries retire after commitment,
while multi-event queries continue monitoring with
the updated reference.

\subsection{Proactive Answering Score}
\label{sec:pas}

\begin{figure}[t]
    \centering
    \includegraphics[width=0.8\columnwidth]{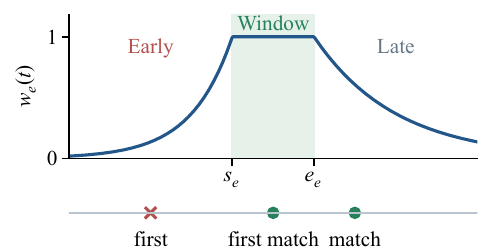}
    
\caption{\textbf{Proactive Answering Score (PAS).}
Timing credit is maximal within the evidence window and decays outside it.
Green dots indicate matching responses, while the red cross denotes a nonmatching response.
PAS@1 evaluates the first eligible response, whereas PAS@m averages matching responses.}
    \label{fig:pas}
\end{figure}

PAS combines answer-key matching with temporal credit. As shown in Fig.~\ref{fig:pas},
for event $e$, let $s_e$ and $e_e$ be its evidence-window start and end times, and let $t$ denote response time in seconds.
The timing weight is
\begin{equation}
\small
 w_e(t)=\begin{cases}
 1,&s_e\leq t\leq e_e,\\
 \exp[-\alpha(s_e-t)/\tau_D],&t<s_e,\\
 \exp[-\beta(t-e_e)/\tau_D],&t>e_e,
 \end{cases}
\label{eq:timing}
\end{equation}
where $\tau_D$ is a duration scale for task $D$ so that penalties are comparable across tasks with different event lengths, and $\alpha=2>\beta=1$ because an early response is unsupported by the evidence, whereas a late one is merely stale.
Let $\mathcal T_i$ be the responses $(t,\widehat k)$ recorded for item $i$, each emitted at time $t$ with predicted key $\widehat k$, and let $k_e$ be the ground-truth key of event $e$.
Both variants score a set $\mathcal R_e$ of responses per event, giving each response credit only if its key is correct and weighting that credit by its timing:
\begin{equation}
\small
\begin{aligned}
 \mathrm{PAS}=\frac{100}{N_E+N_H}\Big(&\sum_{e}\frac{1}{|\mathcal R_e|}\sum_{(t,\widehat k)\in\mathcal R_e}\mathbf 1[\widehat k=k_e]\,w_e(t)\\
 &+\sum_{i\in\mathcal H}\mathbf 1[\mathcal T_i=\varnothing]\Big),
\end{aligned}
\label{eq:pas}
\end{equation}
where $N_E$ counts answerable events, $\mathcal H$ is the set of the $N_H$ hold items that should receive no response, and an empty $\mathcal R_e$ contributes zero.
The two variants differ only in $\mathcal R_e$.
PAS@1 scores the single committed response, the first response attributed to the event, and asks whether the model committed at the right moment; committing early with a wrong key scores zero.
PAS@m scores every response with the correct key and asks whether all of them were well timed, so the gap between the two exposes mistimed responses beyond the first commitment.
Hold items earn credit only for silence, so a policy that triggers often cannot inflate either score.
Because identical in-window repeats each receive unit weight, PAS alone does not penalize them; we therefore also report out-of-window triggers (OOB) and repeated in-window matches (OVER).
Appendix~\ref{sec:pas_details} specifies response attribution and answer keys per benchmark, $\tau_D$, the evidence windows, and the diagnostic definitions.

\section{Experiments}
\label{sec:experiments}

\subsection{Experimental Setup}
\label{sec:setup}

\textbf{Benchmarks.}
We evaluate three complementary settings in which a model must monitor incoming video and decide when to respond to a standing query.
\textbf{OVO-Bench FAR} (Forward Active Responding)~\cite{niu2025ovobench} requires answering as relevant evidence becomes available.
Its subtasks cover Sequential Steps Recognition (SSR), Repetition Event Count (REC), and Clues Reveal Responding (CRR): tracking procedural steps, counting repeated events, and waiting for clues that resolve a question, respectively.
These tasks test whether a model can maintain context and update its responses as the video unfolds.
\textbf{StreamingBench-PO} (Proactive Output)~\cite{lin2024streamingbench} tests whether a model responds when a query-specified condition is met.
Our evaluation uses single-answer episodes, emphasizing the accuracy and timing of the committed response.
\textbf{IPIBench-PM} (Proactive Monitoring)~\cite{li2026ipibench} evaluates timely triggering, understanding of the triggering event, and consistent responses to repeated target events.
It therefore tests continued monitoring beyond a single successful response.
Split sizes and execution protocols are provided in Appendix~\ref{sec:setup_details}.

\noindent\textbf{Metrics and Baselines.}
For FAR and PO, we report PAS@1 and PAS@m, out-of-window triggers per event (OOB), and excess in-window matches per event (OVER), as defined in Sec.~\ref{sec:pas}.
Tables use Trig. for emitted trigger counts and Tokens for total visual-plus-text input tokens. Higher PAS scores and lower OOB, OVER, and input cost are preferred.
For PM, we use official Proactive Timing (PT), Proactive Understanding (PU), and Repeated Proactiveness (RP) scores, with $\mathrm{PM.Avg}=(\mathrm{PT}+\mathrm{PU}+\mathrm{RP})/3$.
For FAR and PO, we compare with state-of-the-art methods MMDuet~\cite{wang2025mmduet}, FluxMem~\cite{xie2026fluxmem}, and Em-Garde~\cite{zheng2026emgarde}, retaining their native backbones and streaming mechanisms in our evaluation harness.
PM baselines marked $\dagger$ are quoted from IPIBench~\cite{li2026ipibench}; backbone-matched dense baselines are reported separately.

\noindent\textbf{Implementation Details.}
StreamingWAS uses frozen \textbf{Qwen2.5-VL-7B-Instruct}~\cite{bai2025qwen25vl} by default, with causal input at 1 FPS, greedy decoding, and shared controller thresholds across benchmarks.
Experiments use 8$\times$A100-40GB GPUs without task-specific training or threshold tuning.
We also assess generalization to two additional backbones.
Appendix~\ref{sec:setup_details} provides evaluation splits, baseline versions, backbone configurations, and timing and cost protocols.

\subsection{Main Results}
\label{sec:main_results}

We first ask whether answering selectively improves proactive quality at lower cost, across the three regimes in turn.

\noindent\textbf{OVO-FAR.}
As shown in Table~\ref{tab:far_macro}, StreamingWAS achieves the highest PAS@1 (32.4) and PAS@m (47.0) among the evaluated methods, demonstrating strong proactive answering performance.
Notably, StreamingWAS outperforms FluxMem in both metrics while requiring approximately 26$\times$ fewer input tokens (2.31M vs. 60.84M), achieving a favorable performance--efficiency trade-off (Appendix~\ref{sec:additional_results}, Fig.~\ref{fig:far_quality_cost}).
These results suggest that effective streaming understanding depends not only on maintaining visual context, but also on selectively determining when the accumulated evidence warrants a response.
By combining bounded evidence memory with selective VLM decoding, StreamingWAS achieves higher proactive answering scores without relying on frequent generation or extensive visual context.
Per-subtask results and the quality--cost trade-off are provided in Appendix~\ref{sec:far_breakdown}.

\noindent\textbf{StreamingBench-PO.}
As reported in Table~\ref{tab:po}, StreamingWAS achieves the highest PAS@1 (40.1), substantially outperforming the next-best evaluated baseline (10.4).
Notably, it produces only 34 responses, compared with 5,520 from MMDuet, while achieving markedly better proactive answering performance.
With no redundant in-window responses (OVER = 0.00) and a low out-of-boundary rate (OOB = 0.40), these results highlight the importance of selective commitment in identifying appropriate response times rather than relying on frequent decoding.
StreamingWAS also achieves the highest PAS@m (40.1), further demonstrating its effectiveness in proactive response control.
The quality--cost trade-off on PO is plotted in Appendix~\ref{sec:po_cost}.

\begin{table}[t]
\centering
\caption{\textbf{OVO-Bench FAR average over SSR/REC/CRR.}
PAS@1 scores the first matching response per event; PAS@m averages the timing weight over all matching responses.
OOB and OVER are per-event counts;
Trigger and token counts are averages of the subtask totals. The best is in \textbf{bold}.}
\label{tab:far_macro}
\fittable{\columnwidth}{
\setlength{\tabcolsep}{1pt}
\begin{tabular}{@{}lrrrrrr@{}}
\toprule
System & PAS@1 & PAS@m & OOB & OVER & Trig. & Tokens\\
\midrule
MMDuet & 12.7 & 19.0 & 64.69 & 1.86 & 3,570 & 0.89M\\
FluxMem & 28.4 & 30.1 & 10.41 & 5.03 & 2,356 & 60.84M\\
Em-Garde & 26.1 & 35.7 & \textbf{1.90} & \textbf{0.38} & \textbf{259} & \textbf{0.23M}\\
\textbf{StreamingWAS} & \textbf{32.4} & \textbf{47.0} & 7.23 & 3.83 & 1,579 & 2.31M\\
\bottomrule
\end{tabular}}
\end{table}

\begin{table}[t]
\centering
\caption{\textbf{StreamingBench-PO.} OOB and OVER are per-event counts; tokens are episode totals.}
\label{tab:po}
\fittable{\columnwidth}{
\setlength{\tabcolsep}{1pt}
\begin{tabular}{@{}lrrrrrr@{}}
\toprule
System & PAS@1 & PAS@m & OOB & OVER & Trig. & Tokens\\
\midrule
MMDuet & 10.4 & 1.3 & 109.62 & 0.06 & 5,520 & 1.59M\\
FluxMem & 0.0 & 1.0 & 0.16 & 0.08 & 13 & 7.74M\\
Em-Garde & 10.1 & 10.1 & \textbf{0.04} & 0.00 & 7 & \textbf{0.01M}\\
\textbf{StreamingWAS} & \textbf{40.1} & \textbf{40.1} & 0.40 & \textbf{0.00} & 34 & 1.29M\\
\bottomrule
\end{tabular}}
\end{table}

\noindent\textbf{IPIBench-PM.}
As recorded in Table~\ref{tab:ipi}, StreamingWAS achieves a PM.Avg of 18.53 without additional training, substantially outperforming the published online baseline Dispider (7.06).
It also improves over the same-backbone zero-shot reference (17.24), demonstrating that evidence-guided response control can enhance proactive monitoring with a frozen VLM.
Unlike offline zero-shot evaluation within ground-truth-centered temporal windows, StreamingWAS determines response timing causally from the incoming video stream.
These results highlight its ability to jointly maintain visual context and selectively respond to relevant events without predefined response times.

\begin{table}[t]
\centering
\caption{\textbf{IPIBench Proactive Monitoring.}
Official benchmark metrics; $\dagger$ is transcribed from Table~2 of IPIBench~\cite{li2026ipibench}. Other rows are our evaluations.}
\label{tab:ipi}
\fittable{\columnwidth}{
\setlength{\tabcolsep}{1pt}
\begin{tabular}{@{}lrrrr@{}}
\toprule
System & PT & PU & RP & PM.Avg\\
\midrule
Qwen2.5-VL-7B zero-shot & 30.4 & 6.7 & 14.6 & 17.24\\
InternVL3-8B zero-shot & 39.5 & 7.0 & 4.7 & 17.06\\
\midrule
Dispider~\cite{qian2025dispider}$^\dagger$ & 18.72 & 0.65 & 1.82 & 7.06\\
\midrule
\textbf{StreamingWAS (Qwen2.5-VL-7B)} & 37.2 & 14.1 & 4.2 & \textbf{18.53}\\
\bottomrule
\end{tabular}}
\end{table}

\subsection{Ablation Study}
\label{sec:ablation}

We examine the contributions of temporal selection (TS) and selective commitment (Trigger) while keeping hierarchical memory (HM) fixed.
Unlike TS and Trigger, HM cannot be disabled directly without changing the evidence readout used by both the controller and decoder, so we evaluate it separately at the end of this section.
Table~\ref{tab:ablation} reports the OVO-FAR and StreamingBench-PO results for the first two components.

\noindent\textbf{Temporal selection.}
Removing TS increases FAR input tokens from 2.31M to 2.98M, while PAS@1 remains nearly unchanged (32.4 vs. 32.0).
This suggests that TS filters redundant visual observations while preserving most of the evidence needed for timely responses.
The additional frames without TS also lead to more triggers and out-of-boundary responses, indicating that denser frame admission does not necessarily improve response timing.
On PO, the effect on PAS@1 is similarly small.
These results characterize TS primarily as an efficiency mechanism that reduces redundant evidence rather than consistently improving answer quality across tasks.

\noindent\textbf{Selective commitment.}
Removing the trigger degrades PO PAS@1 from 40.1 to 9.7, despite producing many more responses.
Notably, PAS@m increases without the trigger, as repeated responses provide additional opportunities to match the target window, even when the first response is premature.
This distinction highlights why proactive answering requires controlling the initial commitment rather than simply generating more frequently.
On FAR, PAS@1 remains nearly unchanged, but disabling the controller more than doubles input-token cost (2.31M to 5.42M) and substantially increases out-of-boundary and redundant responses.
Overall, these results show that selective commitment is essential for timely proactive answering, while reducing unnecessary decoding and repeated responses.

\begin{table}[t]
\centering
\caption{\textbf{Ablation study on FAR and PO.}
Disabling the controller reduces PO PAS@1 and increases FAR cost; removing temporal selection mainly increases FAR cost.}
\label{tab:ablation}
\fittable{\columnwidth}{
\setlength{\tabcolsep}{1pt}
\begin{tabular}{@{}lrrrrrr@{}}
\toprule
Config & PAS@1 & PAS@m & OOB & OVER & Trig. & Tokens\\
\midrule
\multicolumn{7}{@{}l}{\textit{OVO-FAR}}\\
$-$TS & 32.0 & 49.4 & 8.95 & 4.88 & 2,012 & 2.98M\\
$-$Trigger & 32.3 & 49.0 & 14.44 & 8.67 & 3,443 & 5.42M\\
StreamingWAS & 32.4 & 47.0 & 7.23 & 3.83 & 1,579 & 2.31M\\
\midrule
\multicolumn{7}{@{}l}{\textit{StreamingBench-PO}}\\
$-$TS & 39.8 & 39.8 & 0.44 & 0.00 & 37 & 1.32M\\
$-$Trigger & 9.7 & 59.0 & 7.06 & 4.00 & 603 & 1.29M\\
StreamingWAS & 40.1 & 40.1 & 0.40 & 0.00 & 34 & 1.29M\\
\bottomrule
\end{tabular}}
\end{table}

\noindent\textbf{Hierarchical memory.}
To isolate HM, we fix the trigger to each query's annotated time and score the memory readout alone on OVO-Bench's two accuracy-based scenarios, Real-Time Visual Perception (RVP) and Backward Tracing (BT), which test what the retained evidence supports at a given moment rather than when to answer.
Table~\ref{tab:hm_accuracy} compares this readout with the same frozen backbone reading 16 uniformly sampled frames under the same 4,096-token budget, and with the two online baselines used elsewhere in the paper, FluxMem and Dispider, as published.
With the backbone and budget held fixed, HM raises RVP from 73.15 to 74.12 and BT from 49.39 to 56.17: recent frames kept at fine resolution preserve real-time perception, while coarse and semantic summaries supply the past context that backward tracing requires.
The readout also exceeds FluxMem, the training-free memory baseline, by 6.7 points on RVP and 9.4 on BT.
The per-subtask breakdown and the full leaderboard are given in Appendix~\ref{sec:ovo_accuracy}.

\begin{table}[t]
\centering
\caption{\textbf{Hierarchical memory on OVO-Bench accuracy tasks.}
Average accuracy (\%) on Real-Time Visual Perception (RVP) and Backward Tracing (BT) with the trigger fixed to the annotated query time; Overall is their mean.
The last two rows share the same frozen Qwen2.5-VL-7B; rows marked $\dagger$ are as published~\cite{niu2025ovobench}; $\star$ is our reproduced result based on the public code, which is better than FluxMem~\cite{xie2026fluxmem}.}
\label{tab:hm_accuracy}
\fittable{\columnwidth}{
\setlength{\tabcolsep}{1pt}
\begin{tabular}{@{}lcccc@{}}
\toprule
Readout & \#F & RVP & BT & Overall\\
\midrule
Dispider$^\dagger$ & 1 fps & 54.55 & 36.06 & 45.31\\
FluxMem$^\star$ & 1 fps & 67.40 & 46.81 & 57.11\\
Qwen2.5-VL-7B (uniform) & 16 & 73.15 & 49.39 & 61.27\\
\textbf{+ hierarchical memory (ours)} & 1 fps & \textbf{74.12} & \textbf{56.17} & \textbf{65.15}\\
\bottomrule
\end{tabular}}
\end{table}

\subsection{Further Analysis}
\label{sec:further_analysis}

\noindent\textbf{Backbone generality.}
As a training-free framework, StreamingWAS can be
applied to different frozen VLM backbones without
model-specific fine-tuning.
Table~\ref{tab:backbones} compares StreamingWAS
with dense probing using the same backbone on FAR.
Across all three backbones, StreamingWAS improves
PAS@1 while reducing both response frequency and
input-token cost.
For example, Qwen3-VL-8B improves from 29.8 to
32.7 PAS@1 while using approximately 14$\times$
fewer input tokens (17.04M vs. 1.23M).
Although PAS@m decreases across the backbones,
the consistent PAS@1--cost improvements demonstrate
the transferability of selective response control
without additional training.

\noindent\textbf{PAS timing weight.}
To examine sensitivity to the temporal scoring
function, we re-score the same response streams
under different $(\alpha,\beta)$ settings
(Appendix~\ref{sec:pas_sensitivity}).
The default $(2,1)$ assigns a stronger penalty
to early responses and yields the lowest PAS@1
for StreamingWAS among the tested settings.
The improvements under alternative weights
indicate that its first-response performance
is not dependent on a favorable choice of
timing penalties.

\begin{table}[t]
\centering
\caption{\textbf{Backbone generality on OVO-FAR.}
StreamingWAS improves PAS@1 and reduces input tokens on every tested backbone, while PAS@m decreases.}
\label{tab:backbones}
\fittable{\columnwidth}{
\setlength{\tabcolsep}{1pt}
\begin{tabular}{@{}lrrrrrr@{}}
\toprule
Config & PAS@1 & PAS@m & OOB & OVER & Trig. & Tokens\\
\midrule
\multicolumn{7}{@{}l}{\textit{Qwen2.5-VL-7B}}\\
dense zero-shot & 31.8 & 49.9 & 19.34 & 11.63 & 4,693 & 17.58M\\
+ StreamingWAS & \textbf{32.4} & 47.0 & \textbf{7.23} & \textbf{3.83} & \textbf{1,579} & \textbf{2.31M}\\
\midrule
\multicolumn{7}{@{}l}{\textit{Qwen3-VL-8B}}\\
dense zero-shot & 29.8 & 48.5 & 21.21 & 12.48 & 4,693 & 17.04M\\
+ StreamingWAS & \textbf{32.7} & 47.7 & \textbf{5.11} & \textbf{2.31} & \textbf{1,054} & \textbf{1.23M}\\
\midrule
\multicolumn{7}{@{}l}{\textit{InternVL3-8B}}\\
dense zero-shot & 26.8 & 49.3 & 22.63 & 12.75 & 4,693 & 18.94M\\
+ StreamingWAS & \textbf{29.1} & 43.4 & \textbf{3.23} & \textbf{1.33} & \textbf{625} & \textbf{1.35M}\\
\bottomrule
\end{tabular}}
\end{table}

\subsection{Case Study}
\label{sec:case_study}

\begin{figure}[t]
    \centering
    \includegraphics[width=0.75\columnwidth]{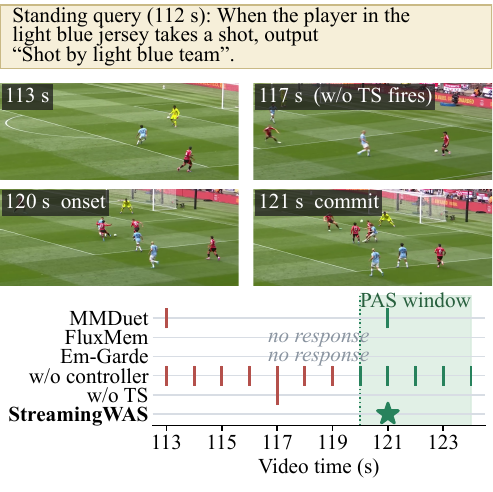}
    \caption{\textbf{A recorded StreamingBench-PO case.}
    The timeline shows recorded emissions of the baselines and of our ablations over the same episode; green marks fall inside the window and red marks outside it.}
    \label{fig:po_case_study}
\end{figure}

Figure~\ref{fig:po_case_study} illustrates how
StreamingWAS controls response timing on a
StreamingBench-PO example~\cite{lin2024streamingbench}.
At 112\,s, the model receives a query asking it to
report when a player in a light blue jersey takes a shot.
StreamingWAS remains silent until 121\,s, one second
after the annotated event onset, and commits a single
response within the valid PAS window.
In contrast, removing TS causes a premature response
at 117\,s, while the opposing team still possesses
the ball.
Without the controller, the model responds every
second from 113 to 124\,s, producing seven premature
and four redundant in-window responses.
The baselines show the two failure modes that PAS
penalizes: MMDuet responds at 113\,s, before the
player has the ball, and again at 121\,s, so its first
response is premature, whereas FluxMem and Em-Garde
never respond within the episode.
This example illustrates how temporal selection and
selective commitment jointly support timely responses
while avoiding both premature and missing answers.
Further recorded episodes, including a multi-event FAR query, are shown in Appendix~\ref{sec:qualitative}.

\subsection{Discussion and Future Directions}
\label{sec:discussion}

Our results highlight the importance of separating
evidence retention from response commitment in
proactive streaming video understanding.
Temporal selection and hierarchical memory maintain
a compact, bounded visual context, while selective
commitment enables frozen VLMs to respond at
appropriate moments without frequent decoding.
The consistent PAS@1--cost improvements across
different backbones further support the generality
of this training-free framework.

Beyond proactive answering, an important research
direction is proactive multimodal interaction, where
an agent must decide not only when to respond, but
also when and how to act in a continuously evolving
environment.
Such settings introduce a broader problem of
coordinating perception, reasoning, and actions
through environmental feedback.
Extending selective commitment from response timing
to interactive decision-making offers a promising
direction for future research.

\section{Conclusion}
\label{sec:conclusion}

We presented \textbf{StreamingWAS}, a training-free framework that enables a frozen VLM to watch continuously and answer selectively: temporal selection and hierarchical memory keep a bounded record of the stream, and an evidence-guided trigger commits an answer only when the retained evidence is relevant to the query and has changed since the last commitment.
We also introduced PAS, which scores responses by both correctness and timing.
Across proactive benchmarks and backbones, StreamingWAS improves proactive answering quality while processing far fewer visual tokens and invoking the decoder far less often.
These findings offer a practical foundation for developing
efficient and responsive multimodal agents that continuously
perceive and interact with dynamic environments.

\section*{LLM Usage Statement}
We used generative AI tools to improve the clarity and presentation of our writing, assist in developing experimental and analysis code, and support figure preparation based on our results. We carefully reviewed and verified all AI-assisted content and take full responsibility for the final manuscript, experimental results, code, and figures.

{
    \small
    \bibliographystyle{ieeenat_fullname}
    \bibliography{main}

@article{zhang2026streamscout,
  title={StreamScout: Learning When to Look Deeper for Streaming Video Understanding},
  author={Zhang, Ce and Bi, Jing and He, Jinxi and Zhang, Jianshu and Lin, Jingyang and Xiao, Yunzhong and Fu, Minghao and Xie, Yaqi and Xie, Zhentao and Chen, Weicong and others},
  journal={arXiv preprint arXiv:2609.00291},
  year={2026}
}

@inproceedings{song-etal-2026-figex2,
    title = "{F}ig{E}x2: Visual-Conditioned Panel Detection and Captioning for Scientific Compound Figures",
    author = "Song, Jifeng  and
      Das, Arun  and
      Wang, Pan  and
      Ji, Hui  and
      Zhao, Kun  and
      Huang, Yufei",
    booktitle = "Proceedings of the 2026 Conference on Empirical Methods in Natural Language Processing",
    month = oct,
    year = "2026",
    publisher = "Association for Computational Linguistics",
    pages = "44132--44146",
}

@article{yang2026videodetective,
  title={VideoDetective: Clue Hunting via both Extrinsic Query and Intrinsic Relevance for Long Video Understanding},
  author={Yang, Ruoliu and Wu, Chu and Shan, Caifeng and He, Ran and Fu, Chaoyou},
  journal={arXiv preprint arXiv:2603.22285},
  year={2026}
}

@article{wang2026models,
  title={From models to systems: A comprehensive survey of efficient multimodal learning},
  author={Wang, Pan and Song, Siwei and Ji, Hui and Cao, Siqi and Yu, Heng and Liu, Zhijian and Yang, Huanrui and Lin, Yingyan Celine and Chen, Beidi and Bansal, Mohit and others},
  journal={Transactions on Machine Learning Research},
  year={2026}
}

@article{li2025industrynav,
  title={Industrynav: Exploring spatial reasoning of embodied agents in dynamic industrial navigation},
  author={Li, Yifan and Li, Lichi and Dao, Anh and Zhou, Xinyu and Huang, Wenjun and Ma, Tianyi and Qiao, Yicheng and Mai, Zheda and Lee, Daeun and Chen, Zichen and others},
  journal={arXiv preprint arXiv:2511.17384},
  year={2025}
}

@article{zhang2026morse,
  title={MORSE: Optimizing Streaming Memory Design via Open-World Auto-Research},
  author={Zhang, Ce and Zhang, Jianshu and He, Jinxi and Yang, Xiyuan and Wang, Pan and Liu, Han and Sycara, Katia and Xie, Yaqi},
  journal={arXiv preprint arXiv:2611.30011},
  year={2026}
}

@inproceedings{xie2026fluxmem,
  title = {{FluxMem}: Adaptive Hierarchical Memory for Streaming Video Understanding},
  author = {Xie, Yiweng and He, Bo and Wang, Junke and Zheng, Xiangyu and Ye, Ziyi and Wu, Zuxuan},
  year = {2026},
  booktitle = {Proceedings of the IEEE/CVF Conference on Computer Vision and Pattern Recognition (CVPR)},
  url = {https://openaccess.thecvf.com/content/CVPR2026/papers/Xie_FluxMem_Adaptive_Hierarchical_Memory_for_Streaming_Video_Understanding_CVPR_2026_paper.pdf},
}

@inproceedings{wang2025mmduet,
  title = {{VideoLLM} Knows When to Speak: Enhancing Time-Sensitive Video Comprehension with Video-Text Duet Interaction Format},
  author = {Wang, Yueqian and Meng, Xiaojun and Wang, Yuxuan and Liang, Jianxin and Wei, Jiansheng and Zhang, Huishuai and Zhao, Dongyan},
  year = {2025},
  booktitle = {Findings of the Association for Computational Linguistics: EMNLP 2025},
  pages = {6338--6359},
  doi = {10.18653/v1/2025.findings-emnlp.336},
  url = {https://aclanthology.org/2025.findings-emnlp.336/},
}

@article{zheng2026emgarde,
  title = {{Em-Garde}: A Propose-Match Framework for Proactive Streaming Video Understanding},
  author = {Zheng, Yikai and Ding, Xin and Yang, Yifan and Jiang, Shiqi and Wu, Hao and Zhang, Qianxi and Wang, Weijun and Cao, Ting and Liu, Yunxin},
  year = {2026},
  journal = {arXiv preprint arXiv:2603.19054},
  url = {https://arxiv.org/abs/2603.19054},
}

@inproceedings{niu2025ovobench,
  title = {{OVO-Bench}: How Far is Your {Video-LLMs} from Real-World Online Video Understanding?},
  author = {Niu, Junbo and Li, Yifei and Miao, Ziyang and Ge, Chunjiang and Zhou, Yuanhang and He, Qihao and Dong, Xiaoyi and Duan, Haodong and Ding, Shuangrui and Qian, Rui and Zhang, Pan and Zang, Yuhang and Cao, Yuhang and He, Conghui and Wang, Jiaqi},
  year = {2025},
  booktitle = {Proceedings of the IEEE/CVF Conference on Computer Vision and Pattern Recognition (CVPR)},
  pages = {18902--18913},
  url = {https://openaccess.thecvf.com/content/CVPR2025/html/Niu_OVO-Bench_How_Far_is_Your_Video-LLMs_from_Real-World_Online_Video_CVPR_2025_paper.html},
}

@article{lin2024streamingbench,
  title = {{StreamingBench}: Assessing the Gap for {MLLMs} to Achieve Streaming Video Understanding},
  author = {Lin, Junming and Fang, Zheng and Chen, Chi and Wan, Zihao and Luo, Fuwen and Li, Peng and Liu, Yang and Sun, Maosong},
  year = {2024},
  journal = {arXiv preprint arXiv:2411.03628},
  url = {https://arxiv.org/abs/2411.03628},
}

@article{li2026ipibench,
  title = {{IPIBench}: Evaluating Interactive Proactive Intelligence of {MLLMs} under Continuous Streams},
  author = {Li, Jinzhao and Chen, Yinuo and Song, Wenxuan and Lei, Yijia and Zhang, Yichi and Yan, Honglei and Pan, Panwang and Liu, Miao},
  year = {2026},
  journal = {arXiv preprint arXiv:2605.27074},
  url = {https://arxiv.org/abs/2605.27074},
}

@article{wang2025proactivevideoqa,
  title = {{ProactiveVideoQA}: A Comprehensive Benchmark Evaluating Proactive Interactions in Video Large Language Models},
  author = {Wang, Yueqian and Meng, Xiaojun and Wang, Yifan and Zhang, Huishuai and Zhao, Dongyan},
  year = {2025},
  journal = {arXiv preprint arXiv:2507.09313},
  url = {https://arxiv.org/abs/2507.09313},
}

@inproceedings{qian2025dispider,
  title = {{Dispider}: Enabling Video {LLMs} with Active Real-Time Interaction via Disentangled Perception, Decision, and Reaction},
  author = {Qian, Rui and Ding, Shuangrui and Dong, Xiaoyi and Zhang, Pan and Zang, Yuhang and Cao, Yuhang and Lin, Dahua and Wang, Jiaqi},
  year = {2025},
  booktitle = {Proceedings of the IEEE/CVF Conference on Computer Vision and Pattern Recognition (CVPR)},
  pages = {24045--24055},
  url = {https://openaccess.thecvf.com/content/CVPR2025/html/Qian_Dispider_Enabling_Video_LLMs_with_Active_Real-Time_Interaction_via_Disentangled_CVPR_2025_paper.html},
}

@article{bai2025qwen25vl,
  title = {{Qwen2.5-VL} Technical Report},
  author = {Bai, Shuai and Chen, Keqin and Liu, Xuejing and Wang, Jialin and Ge, Wenbin and Song, Sibo and Dang, Kai and Wang, Peng and Wang, Shijie and Tang, Jun and Zhong, Humen and Zhu, Yuanzhi and Yang, Mingkun and Li, Zhaohai and Wan, Jianqiang and Wang, Pengfei and Ding, Wei and Fu, Zheren and Xu, Yiheng and Ye, Jiabo and Zhang, Xi and Xie, Tianbao and Cheng, Zesen and Zhang, Hang and Yang, Zhibo and Xu, Haiyang and Lin, Junyang},
  year = {2025},
  journal = {arXiv preprint arXiv:2502.13923},
  url = {https://arxiv.org/abs/2502.13923},
}

@article{bai2025qwen3vl,
  title = {{Qwen3-VL} Technical Report},
  author = {Bai, Shuai and Cai, Yuxuan and Chen, Ruizhe and Chen, Keqin and Chen, Xionghui and Cheng, Zesen and Deng, Lianghao and Ding, Wei and Gao, Chang and Ge, Chunjiang and Ge, Wenbin and Guo, Zhifang and Huang, Qidong and Huang, Jie and Huang, Fei and Hui, Binyuan and Jiang, Shutong and Li, Zhaohai and Li, Mingsheng and Li, Mei and Li, Kaixin and Lin, Zicheng and Lin, Junyang and Liu, Xuejing and Liu, Jiawei and Liu, Chenglong and Liu, Yang and Liu, Dayiheng and Liu, Shixuan and Lu, Dunjie and Luo, Ruilin and Lv, Chenxu and Men, Rui and Meng, Lingchen and Ren, Xuancheng and Ren, Xingzhang and Song, Sibo and Sun, Yuchong and Tang, Jun and Tu, Jianhong and Wan, Jianqiang and Wang, Peng and Wang, Pengfei and Wang, Qiuyue and Wang, Yuxuan and Xie, Tianbao and Xu, Yiheng and Xu, Haiyang and Xu, Jin and Yang, Zhibo and Yang, Mingkun and Yang, Jianxin and Yang, An and Yu, Bowen and Zhang, Fei and Zhang, Hang and Zhang, Xi and Zheng, Bo and Zhong, Humen and Zhou, Jingren and Zhou, Fan and Zhou, Jing and Zhu, Yuanzhi and Zhu, Ke},
  year = {2025},
  journal = {arXiv preprint arXiv:2511.21631},
  url = {https://arxiv.org/abs/2511.21631},
}

@article{zhu2025internvl3,
  title = {{InternVL3}: Exploring Advanced Training and Test-Time Recipes for Open-Source Multimodal Models},
  author = {Zhu, Jinguo and Wang, Weiyun and Chen, Zhe and Liu, Zhaoyang and Ye, Shenglong and Gu, Lixin and Tian, Hao and Duan, Yuchen and Su, Weijie and Shao, Jie and Gao, Zhangwei and Cui, Erfei and Wang, Xuehui and Cao, Yue and Liu, Yangzhou and Wei, Xingguang and Zhang, Hongjie and Wang, Haomin and Xu, Weiye and Li, Hao and Wang, Jiahao and Deng, Nianchen and Li, Songze and He, Yinan and Jiang, Tan and Luo, Jiapeng and Wang, Yi and He, Conghui and Shi, Botian and Zhang, Xingcheng and Shao, Wenqi and He, Junjun and Xiong, Yingtong and Qu, Wenwen and Sun, Peng and Jiao, Penglong and Lv, Han and Wu, Lijun and Zhang, Kaipeng and Deng, Huipeng and Ge, Jiaye and Chen, Kai and Wang, Limin and Dou, Min and Lu, Lewei and Zhu, Xizhou and Lu, Tong and Lin, Dahua and Qiao, Yu and Dai, Jifeng and Wang, Wenhai},
  year = {2025},
  journal = {arXiv preprint arXiv:2504.10479},
  url = {https://arxiv.org/abs/2504.10479},
}

@article{li2025llavaonevision,
  title = {{LLaVA-OneVision}: Easy Visual Task Transfer},
  author = {Li, Bo and Zhang, Yuanhan and Guo, Dong and Zhang, Renrui and Li, Feng and Zhang, Hao and Zhang, Kaichen and Zhang, Peiyuan and Li, Yanwei and Liu, Ziwei and Li, Chunyuan},
  year = {2025},
  journal = {Transactions on Machine Learning Research},
  url = {https://openreview.net/forum?id=zKv8qULV6n},
}

@inproceedings{azad2026streamready,
  title = {{StreamReady}: Learning What to Answer and When in Long Streaming Videos},
  author = {Azad, Shehreen and Vineet, Vibhav and Rawat, Yogesh Singh},
  booktitle = {Proceedings of the IEEE/CVF Conference on Computer Vision and Pattern Recognition},
  year = {2026},
  pages = {40494--40504},
  url = {https://sacrcv.github.io/StreamReady-website/},
}

@inproceedings{song2024moviechat,
  title = {{MovieChat}: From Dense Token to Sparse Memory for Long Video Understanding},
  author = {Song, Enxin and Chai, Wenhao and Wang, Guanhong and Zhang, Yucheng and Zhou, Haoyang and Wu, Feiyang and Chi, Haozhe and Guo, Xun and Ye, Tian and Zhang, Yanting and Lu, Yan and Hwang, Jenq-Neng and Wang, Gaoang},
  year = {2024},
  booktitle = {Proceedings of the IEEE/CVF Conference on Computer Vision and Pattern Recognition (CVPR)},
  pages = {18221--18232},
  url = {https://openaccess.thecvf.com/content/CVPR2024/html/Song_MovieChat_From_Dense_Token_to_Sparse_Memory_for_Long_Video_CVPR_2024_paper.html},
}

@inproceedings{he2024malmm,
  title = {{MA-LMM}: Memory-Augmented Large Multimodal Model for Long-Term Video Understanding},
  author = {He, Bo and Li, Hengduo and Jang, Young Kyun and Jia, Menglin and Cao, Xuefei and Shah, Ashish and Shrivastava, Abhinav and Lim, Ser-Nam},
  year = {2024},
  booktitle = {Proceedings of the IEEE/CVF Conference on Computer Vision and Pattern Recognition (CVPR)},
  pages = {13504--13514},
  url = {https://openaccess.thecvf.com/content/CVPR2024/html/He_MA-LMM_Memory-Augmented_Large_Multimodal_Model_for_Long-Term_Video_Understanding_CVPR_2024_paper.html},
}

@inproceedings{qian2024videostreaming,
  title = {Streaming Long Video Understanding with Large Language Models},
  author = {Qian, Rui and Dong, Xiaoyi and Zhang, Pan and Zang, Yuhang and Ding, Shuangrui and Lin, Dahua and Wang, Jiaqi},
  year = {2024},
  booktitle = {Advances in Neural Information Processing Systems},
  volume = {37},
  pages = {119336--119360},
  url = {https://proceedings.neurips.cc/paper_files/paper/2024/file/d7ce06e9293c3d8e6cb3f80b4157f875-Paper-Conference.pdf},
}

@inproceedings{wang2025videollamb,
  title = {{VideoLLaMB}: Long Streaming Video Understanding with Recurrent Memory Bridges},
  author = {Wang, Yuxuan and Song, Yiqi and Xie, Cihang and Liu, Yang and Zheng, Zilong},
  year = {2025},
  booktitle = {Proceedings of the IEEE/CVF International Conference on Computer Vision (ICCV)},
  pages = {24170--24181},
  url = {https://openaccess.thecvf.com/content/ICCV2025/html/Wang_VideoLLaMB_Long_Streaming_Video_Understanding_with_Recurrent_Memory_Bridges_ICCV_2025_paper.html},
}

@inproceedings{di2025rekv,
  title = {Streaming Video Question-Answering with In-context Video {KV}-Cache Retrieval},
  author = {Di, Shangzhe and Yu, Zhelun and Zhang, Guanghao and Li, Haoyuan and Zhong, Tao and Cheng, Hao and Li, Bolin and He, Wanggui and Shu, Fangxun and Jiang, Hao},
  year = {2025},
  booktitle = {International Conference on Learning Representations (ICLR)},
  url = {https://arxiv.org/abs/2503.00540},
}

@inproceedings{xu2026streamingvlm,
  title = {{StreamingVLM}: Real-Time Understanding for Infinite Video Streams},
  author = {Xu, Ruyi and Xiao, Guangxuan and Chen, Yukang and He, Liuning and Lu, Yao and Han, Song},
  year = {2026},
  booktitle = {International Conference on Learning Representations (ICLR)},
  url = {https://arxiv.org/abs/2510.09608},
}

@inproceedings{yao2025timechatonline,
  title = {{TimeChat-Online}: 80\% Visual Tokens are Naturally Redundant in Streaming Videos},
  author = {Yao, Linli and Li, Yicheng and Wei, Yuancheng and Li, Lei and Ren, Shuhuai and Liu, Yuanxin and Ouyang, Kun and Wang, Lean and Li, Shicheng and Li, Sida and Kong, Lingpeng and Liu, Qi and Zhang, Yuanxing and Sun, Xu},
  year = {2025},
  booktitle = {Proceedings of the 33rd ACM International Conference on Multimedia},
  pages = {10807--10816},
  doi = {10.1145/3746027.3754839},
  url = {https://arxiv.org/abs/2504.17343},
}

@inproceedings{huang2025videochatonline,
  title = {Online Video Understanding: {OVBench} and {VideoChat-Online}},
  author = {Huang, Zhenpeng and Li, Xinhao and Li, Jiaqi and Wang, Jing and Zeng, Xiangyu and Liang, Cheng and Wu, Tao and Chen, Xi and Li, Liang and Wang, Limin},
  year = {2025},
  booktitle = {Proceedings of the IEEE/CVF Conference on Computer Vision and Pattern Recognition (CVPR)},
  url = {https://openaccess.thecvf.com/content/CVPR2025/html/Huang_Online_Video_Understanding_OVBench_and_VideoChat-Online_CVPR_2025_paper.html},
}

@inproceedings{ding2025streammind,
  title = {{StreamMind}: Unlocking Full Frame Rate Streaming Video Dialogue through Event-Gated Cognition},
  author = {Ding, Xin and Wu, Hao and Yang, Yifan and Jiang, Shiqi and Bai, Donglin and Chen, Zhibo and Cao, Ting},
  year = {2025},
  booktitle = {Proceedings of the IEEE/CVF International Conference on Computer Vision (ICCV)},
  url = {https://openaccess.thecvf.com/content/ICCV2025/html/Ding_StreamMind_Unlocking_Full_Frame_Rate_Streaming_Video_Dialogue_through_Event-Gated_ICCV_2025_paper.html},
}

@inproceedings{wang2025streambridge,
  title = {{StreamBridge}: Turning Your Offline Video Large Language Model into a Proactive Streaming Assistant},
  author = {Wang, Haibo and Feng, Bo and Lai, Zhengfeng and Xu, Mingze and Li, Shiyu and Ge, Weifeng and Dehghan, Afshin and Cao, Meng and Huang, Ping},
  year = {2025},
  booktitle = {Advances in Neural Information Processing Systems},
  volume = {38},
  url = {https://proceedings.neurips.cc/paper_files/paper/2025/hash/bf6939f9058a391c47014731b2486e2a-Abstract-Conference.html},
}

@inproceedings{yang2025livestar,
  title = {{LiveStar}: Live Streaming Assistant for Real-World Online Video Understanding},
  author = {Yang, Zhenyu and Zhang, Kairui and Hu, Yuhang and Wang, Bing and Qian, Shengsheng and Wen, Bin and Yang, Fan and Gao, Tingting and Dong, Weiming and Xu, Changsheng},
  year = {2025},
  booktitle = {Advances in Neural Information Processing Systems},
  volume = {38},
  url = {https://papers.nips.cc/paper_files/paper/2025/file/2ce4f0b8e24c45318352068603153590-Paper-Conference.pdf},
}

@inproceedings{fu2025vispeak,
  title = {{ViSpeak}: Visual Instruction Feedback in Streaming Videos},
  author = {Fu, Shenghao and Yang, Qize and Li, Yuan-Ming and Peng, Yi-Xing and Lin, Kun-Yu and Wei, Xihan and Hu, Jian-Fang and Xie, Xiaohua and Zheng, Wei-Shi},
  year = {2025},
  booktitle = {Proceedings of the IEEE/CVF International Conference on Computer Vision (ICCV)},
  url = {https://arxiv.org/abs/2503.12769},
}

@inproceedings{wang2025omnimmi,
  title = {{OmniMMI}: A Comprehensive Multi-modal Interaction Benchmark in Streaming Video Contexts},
  author = {Wang, Yuxuan and Wang, Yueqian and Chen, Bo and Wu, Tong and Zhao, Dongyan and Zheng, Zilong},
  year = {2025},
  booktitle = {Proceedings of the IEEE/CVF Conference on Computer Vision and Pattern Recognition (CVPR)},
  url = {https://openaccess.thecvf.com/content/CVPR2025/html/Wang_OmniMMI_A_Comprehensive_Multi-modal_Interaction_Benchmark_in_Streaming_Video_Contexts_CVPR_2025_paper.html},
}

@inproceedings{xiong2025streamchat,
  title = {Streaming Video Understanding and Multi-round Interaction with Memory-enhanced Knowledge},
  author = {Xiong, Haomiao and Yang, Zongxin and Yu, Jiazuo and Zhuge, Yunzhi and Zhang, Lu and Zhu, Jiawen and Lu, Huchuan},
  year = {2025},
  booktitle = {International Conference on Learning Representations (ICLR)},
  url = {https://proceedings.iclr.cc/paper_files/paper/2025/hash/ad2fa437f7c23e4e9875599c6065d18a-Abstract-Conference.html},
}

@inproceedings{li2025lionfs,
  title = {{LION-FS}: Fast \& Slow Video-Language Thinker as Online Video Assistant},
  author = {Li, Wei and Hu, Bing and Shao, Rui and Shen, Leyang and Nie, Liqiang},
  year = {2025},
  booktitle = {Proceedings of the IEEE/CVF Conference on Computer Vision and Pattern Recognition (CVPR)},
  pages = {3240--3251},
  url = {https://openaccess.thecvf.com/content/CVPR2025/html/Li_LION-FS_Fast__Slow_Video-Language_Thinker_as_Online_Video_Assistant_CVPR_2025_paper.html},
}

@inproceedings{chen2024fastv,
  title = {An Image is Worth 1/2 Tokens After Layer 2: Plug-and-Play Inference Acceleration for Large Vision-Language Models},
  author = {Chen, Liang and Zhao, Haozhe and Liu, Tianyu and Bai, Shuai and Lin, Junyang and Zhou, Chang and Chang, Baobao},
  year = {2024},
  booktitle = {European Conference on Computer Vision (ECCV)},
  url = {https://www.ecva.net/papers/eccv_2024/papers_ECCV/html/10478_ECCV_2024_paper.php},
}

@inproceedings{tang2025aks,
  title = {Adaptive Keyframe Sampling for Long Video Understanding},
  author = {Tang, Xi and Qiu, Jihao and Xie, Lingxi and Tian, Yunjie and Jiao, Jianbin and Ye, Qixiang},
  year = {2025},
  booktitle = {Proceedings of the IEEE/CVF Conference on Computer Vision and Pattern Recognition (CVPR)},
  pages = {29118--29128},
  url = {https://openaccess.thecvf.com/content/CVPR2025/html/Tang_Adaptive_Keyframe_Sampling_for_Long_Video_Understanding_CVPR_2025_paper.html},
}

@inproceedings{zhang2025eyeswideopen,
  title = {Eyes Wide Open: Ego Proactive {Video-LLM} for Streaming Video},
  author = {Zhang, Yulin and Shi, Cheng and Wang, Yang and Yang, Sibei},
  year = {2025},
  booktitle = {Advances in Neural Information Processing Systems (NeurIPS)},
  url = {https://proceedings.neurips.cc/paper_files/paper/2025/hash/141304a37d59ec7f116f3535f1b74bde-Abstract-Conference.html},
}

@inproceedings{wang2026mmduet2,
  title = {{MMDuet2}: Enhancing Proactive Interaction of Video {MLLMs} with Multi-Turn Reinforcement Learning},
  author = {Wang, Yueqian and Liu, Songxiang and Wang, Disong and Xu, Nuo and Wan, Guanglu and Zhang, Huishuai and Zhao, Dongyan},
  year = {2026},
  booktitle = {International Conference on Learning Representations (ICLR)},
  url = {https://arxiv.org/abs/2512.06810},
}

@inproceedings{shou2021gebd,
  title = {Generic Event Boundary Detection: A Benchmark for Event Segmentation},
  author = {Shou, Mike Zheng and Lei, Stan Weixian and Wang, Weiyao and Ghadiyaram, Deepti and Feiszli, Matt},
  year = {2021},
  booktitle = {Proceedings of the IEEE/CVF International Conference on Computer Vision (ICCV)},
  url = {https://openaccess.thecvf.com/content/ICCV2021/html/Shou_Generic_Event_Boundary_Detection_A_Benchmark_for_Event_Segmentation_ICCV_2021_paper.html},
}

@inproceedings{degeest2016online,
  title = {Online Action Detection},
  author = {De Geest, Roeland and Gavves, Efstratios and Ghodrati, Amir and Li, Zhenyang and Snoek, Cees and Tuytelaars, Tinne},
  year = {2016},
  booktitle = {Proceedings of the European Conference on Computer Vision (ECCV)},
  url = {https://doi.org/10.1007/978-3-319-46454-1_17},
}

@inproceedings{fu2025videomme,
  title = {{Video-MME}: The First-Ever Comprehensive Evaluation Benchmark of Multi-modal {LLMs} in Video Analysis},
  author = {Fu, Chaoyou and Dai, Yuhan and Luo, Yongdong and Li, Lei and Ren, Shuhuai and Zhang, Renrui and Wang, Zihan and Zhou, Chenyu and Shen, Yunhang and Zhang, Mengdan and Chen, Peixian and Li, Yanwei and Lin, Shaohui and Zhao, Sirui and Li, Ke and Xu, Tong and Zheng, Xiawu and Chen, Enhong and Shan, Caifeng and He, Ran and Sun, Xing},
  year = {2025},
  booktitle = {Proceedings of the IEEE/CVF Conference on Computer Vision and Pattern Recognition (CVPR)},
  url = {https://openaccess.thecvf.com/content/CVPR2025/html/Fu_Video-MME_The_First-Ever_Comprehensive_Evaluation_Benchmark_of_Multi-modal_LLMs_in_CVPR_2025_paper.html},
}
}

\clearpage
\appendix
\setcounter{table}{0}
\renewcommand{\thetable}{A\arabic{table}}
\renewcommand{\theHtable}{appendix.\arabic{table}}
\setcounter{figure}{0}
\renewcommand{\thefigure}{A\arabic{figure}}
\renewcommand{\theHfigure}{appendix.\arabic{figure}}

\section*{Appendix}

\section{Additional Results}
\label{sec:additional_results}

\begin{table*}[t]
\centering
\caption{\textbf{OVO-Bench accuracy with the trigger disabled.}
Per-subtask accuracy (\%) on Real-Time Visual Perception and Backward Tracing; \#F is the frame input (frames per video or sampling rate).
Overall is the mean of the two scenario averages.
Rows marked $\dagger$ report numbers as published in OVO-Bench~\cite{niu2025ovobench} and FluxMem~\cite{xie2026fluxmem}.
The last band shares the same frozen Qwen2.5-VL-7B, the same 4,096-token budget, and the same answering protocol, with the readout taken either from 16 uniformly sampled frames or from the hierarchical memory; both answer at the annotated query time.
The best online multimodal models are in \textbf{bold}.}
\label{tab:ovo_accuracy}
\fittable{\textwidth}{
\setlength{\tabcolsep}{3pt}
\begin{tabular}{@{}lcrrrrrrrrrrrr@{}}
\toprule
 & & \multicolumn{7}{c}{Real-Time Visual Perception} & \multicolumn{4}{c}{Backward Tracing} & \\
\cmidrule(lr){3-9}\cmidrule(lr){10-13}
Model & \#F & OCR & ACR & ATR & STU & FPD & OJR & Avg & EPM & ASI & HLD & Avg & Overall\\
\midrule
\multicolumn{14}{@{}l}{\textit{Human}}\\
Human agents$^\dagger$ & -- & 93.96 & 92.57 & 94.83 & 92.70 & 91.09 & 94.02 & 93.20 & 92.59 & 93.02 & 91.37 & 92.33 & 92.77\\
\midrule
\multicolumn{14}{@{}l}{\textit{Blind LLM}}\\
GPT-4-turbo (text only)$^\dagger$ & -- & 28.86 & 24.77 & 25.67 & 33.76 & 27.72 & 26.63 & 27.90 & 42.76 & 48.65 & 70.05 & 53.82 & 40.86\\
\midrule
\multicolumn{14}{@{}l}{\textit{Proprietary multimodal, offline}}\\
Gemini 1.5 Pro$^\dagger$ & 1 fps & 85.91 & 66.97 & 79.31 & 58.43 & 63.37 & 61.96 & 69.32 & 58.59 & 76.31 & 52.64 & 62.54 & 65.93\\
GPT-4o$^\dagger$ & 64 & 69.80 & 64.22 & 71.55 & 51.12 & 70.30 & 59.78 & 64.46 & 57.91 & 75.68 & 48.66 & 60.75 & 62.61\\
\midrule
\multicolumn{14}{@{}l}{\textit{Open-source multimodal, offline}}\\
Qwen2-VL-72B$^\dagger$ & 64 & 65.77 & 60.55 & 69.83 & 51.69 & 69.31 & 54.35 & 61.92 & 52.53 & 60.81 & 57.53 & 56.95 & 59.44\\
LLaVA-Video-7B$^\dagger$ & 64 & 69.13 & 58.72 & 68.83 & 49.44 & 74.26 & 59.78 & 63.52 & 56.23 & 57.43 & 7.53 & 40.40 & 51.96\\
LLaVA-OneVision-7B$^\dagger$ & 64 & 66.44 & 57.80 & 73.28 & 53.37 & 71.29 & 61.96 & 64.02 & 54.21 & 55.41 & 21.51 & 43.71 & 53.87\\
Qwen2-VL-7B$^\dagger$ & 64 & 60.40 & 50.46 & 56.03 & 47.19 & 66.34 & 55.43 & 55.98 & 47.81 & 35.48 & 56.08 & 46.46 & 51.22\\
InternVL2-8B$^\dagger$ & 64 & 67.11 & 60.55 & 63.79 & 46.07 & 68.32 & 56.52 & 60.39 & 48.15 & 57.43 & 24.73 & 43.44 & 51.92\\
LongVU-7B$^\dagger$ & 1 fps & 53.69 & 53.21 & 62.93 & 47.75 & 68.32 & 59.78 & 57.61 & 40.74 & 59.46 & 4.84 & 35.01 & 46.31\\
\midrule
\multicolumn{14}{@{}l}{\textit{Open-source multimodal, online}}\\
Dispider$^\dagger$ & 1 fps & 57.72 & 49.54 & 62.07 & 44.94 & 61.39 & 51.63 & 54.55 & 48.48 & 55.41 & 4.30 & 36.06 & 45.31\\
FluxMem$^\dagger$ & 1 fps & 81.21 & 60.55 & 71.55 & 52.25 & 75.25 & 63.59 & 67.40 & 50.17 & \textbf{62.84} & 27.42 & 46.81 & 57.11\\
\midrule
\multicolumn{14}{@{}l}{\textit{Frozen Qwen2.5-VL-7B, same 4,096-token budget (ours)}}\\
Uniform 16 frames, no memory & 16 & 83.22 & 67.89 & 78.45 & 61.80 & 69.31 & 78.26 & 73.15 & 55.89 & 62.16 & 30.11 & 49.39 & 61.27\\
\textbf{+ hierarchical memory (StreamingWAS w/o trigger)} & 1 fps & \textbf{87.25} & \textbf{66.97} & \textbf{75.86} & \textbf{60.67} & \textbf{76.24} & \textbf{77.72} & \textbf{74.12} & \textbf{54.21} & 59.46 & \textbf{54.84} & \textbf{56.17} & \textbf{65.15}\\
\bottomrule
\end{tabular}}
\end{table*}

\subsection{OVO-FAR Subtask Breakdown and Cost}
\label{sec:far_breakdown}
\begin{figure}[h]
    \centering
    \includegraphics[width=\columnwidth]{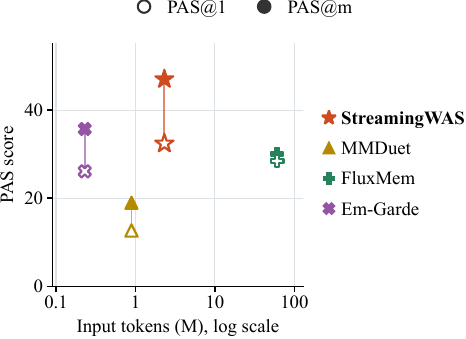}
    \caption{\textbf{Quality versus input-token cost on OVO-FAR.}
    Open and filled markers show macro PAS@1 and PAS@m, respectively; each vertical segment connects the two scores for one method (Table~\ref{tab:far_macro}).
    Upper-left indicates higher quality at lower cost. Input tokens measure decoder input volume, not end-to-end latency.}
    \label{fig:far_quality_cost}
\end{figure}

Table~\ref{tab:far_subtasks} reports the individual SSR, REC, and CRR results underlying the macro-average in Table~\ref{tab:far_macro}.
StreamingWAS achieves the highest SSR PAS@1 (46.5) and PAS@m (50.9), while its REC PAS@1 (17.0) is below MMDuet (18.3).
On CRR, our PAS@1 (33.6) trails Em-Garde (52.4), despite a competitive PAS@m (73.2).
The aggregate improvement is therefore strongest on SSR and does not extend uniformly to REC or CRR.
Figure~\ref{fig:far_quality_cost} plots the macro PAS scores of the same systems against their input-token cost.
StreamingWAS attains the highest PAS@1 and PAS@m at 2.31M tokens, about 26$\times$ fewer than FluxMem (60.84M); Em-Garde is the cheapest system (0.23M) but scores lower on both metrics.

\begin{table}[t]
\centering
\caption{\textbf{OVO-FAR subtask breakdown.}
StreamingWAS leads SSR PAS@1; other systems achieve higher PAS@1 on REC and CRR.}
\label{tab:far_subtasks}
\fittable{\columnwidth}{
\setlength{\tabcolsep}{1pt}
\begin{tabular}{@{}lrrrrrr@{}}
\toprule
Config & PAS@1 & PAS@m & OOB & OVER & Trig. & Tokens\\
\midrule
\multicolumn{7}{@{}l}{\textit{SSR}}\\
MMDuet & 19.5 & 29.8 & 3.57 & 0.70 & 678 & 0.37M\\
FluxMem & 44.0 & 39.2 & 27.74 & 8.79 & 5,387 & 163.76M\\
Em-Garde & 12.1 & 19.2 & 2.73 & 0.15 & 460 & 0.40M\\
\textbf{StreamingWAS} & \textbf{46.5} & \textbf{50.9} & 4.97 & 2.62 & 1,967 & 4.16M\\
\midrule
\multicolumn{7}{@{}l}{\textit{REC}}\\
MMDuet & \textbf{18.3} & \textbf{19.2} & 1.20 & 0.38 & 682 & 0.26M\\
FluxMem & 15.0 & 15.6 & 1.96 & 1.85 & 1,376 & 6.02M\\
Em-Garde & 13.9 & 14.4 & 0.17 & 0.00 & 95 & 0.08M\\
\textbf{StreamingWAS} & 17.0 & 17.0 & 3.49 & 1.13 & 1,713 & 1.25M\\
\midrule
\multicolumn{7}{@{}l}{\textit{CRR}}\\
MMDuet & 0.4 & 8.2 & 189.29 & 4.52 & 9,351 & 2.03M\\
FluxMem & 26.3 & 35.4 & 1.52 & 4.46 & 305 & 12.73M\\
Em-Garde & \textbf{52.4} & \textbf{73.5} & 2.81 & 0.98 & 221 & 0.19M\\
\textbf{StreamingWAS} & 33.6 & 73.2 & 13.25 & 7.75 & 1,056 & 1.52M\\
\bottomrule
\end{tabular}}
\end{table}

\subsection{StreamingBench-PO Quality versus Cost}
\label{sec:po_cost}
\begin{figure}[h]
    \centering
    \includegraphics[width=\columnwidth]{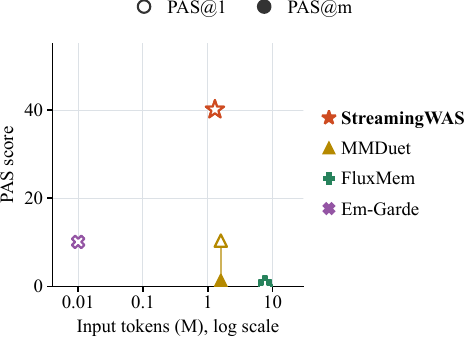}
    \caption{\textbf{Quality versus input-token cost on StreamingBench-PO.}
    Open and filled markers show PAS@1 and PAS@m, respectively; each vertical segment connects the two scores for one method (Table~\ref{tab:po}).
    Upper-left indicates higher quality at lower cost.}
    \label{fig:po_quality_cost}
\end{figure}

Figure~\ref{fig:po_quality_cost} shows the same trade-off on StreamingBench-PO using the values in Table~\ref{tab:po}.
StreamingWAS reaches PAS@1 and PAS@m of 40.1 at 1.29M tokens with 34 responses.
MMDuet spends a similar budget (1.59M) but emits 5,520 responses and scores 10.4 PAS@1; its PAS@m of 1.3 reflects the many mistimed responses.
Em-Garde uses only 0.01M tokens but reaches 10.1, and FluxMem spends the most (7.74M) while scoring 0.0 PAS@1.
Higher proactive quality on PO therefore comes from committing at the right moment rather than from more tokens or more responses.

\subsection{Hierarchical Memory on OVO-Bench Accuracy Tasks}
\label{sec:ovo_accuracy}
Table~\ref{tab:ovo_accuracy} gives the per-subtask results behind Table~\ref{tab:hm_accuracy} of the main paper, where the trigger is fixed to each query's annotated time and the memory readout alone is scored on OVO-Bench's Real-Time Visual Perception and Backward Tracing scenarios~\cite{niu2025ovobench}, together with the full leaderboard for context.
Our rows use frozen Qwen2.5-VL-7B at 1\,FPS with 256 tokens per frame and a 4,096-token readout budget; Overall averages the two scenario averages.
They use generate-and-parse answering, whereas the official script scores option logits, so small differences from the official protocol are possible.

\subsection{Sensitivity to the PAS Timing Weight}
\label{sec:pas_sensitivity}
We re-score the same response streams with three $(\alpha,\beta)$ settings, without rerunning models or retuning the controller (Table~\ref{tab:pas_sensitivity}).
The default $(2,1)$ assigns a stronger penalty to early responses and yields the lowest StreamingWAS PAS@1 among the tested settings on each task.
For SSR, PAS@1 increases from 46.5 to 49.9 under $(1,2)$ and to 50.5 under $(1,1)$; PO increases from 40.1 to 47.5 under either alternative.
Absolute scores are therefore sensitive to the timing weights.
Because this analysis re-scores only StreamingWAS, it does not establish that baseline rankings remain unchanged.

\begin{table}[t]
\centering
\caption{\textbf{PAS sensitivity.} Each entry is PAS@1 / PAS@m. This is scoring-only; the trigger streams are identical.}
\label{tab:pas_sensitivity}
\fittable{\columnwidth}{
\setlength{\tabcolsep}{1pt}
\begin{tabular}{@{}lccc@{}}
\toprule
Task & $(2,1)$ default & $(1,2)$ & $(1,1)$\\
\midrule
SSR & 46.5 / 50.9 & 49.9 / 49.1 & 50.5 / 52.5\\
REC & 17.0 / 17.0 & 17.3 / 16.4 & 19.7 / 19.2\\
CRR & 33.6 / 73.2 & 49.4 / 78.9 & 49.4 / 79.8\\
PO & 40.1 / 40.1 & 47.5 / 47.5 & 47.5 / 47.5\\
\bottomrule
\end{tabular}}
\end{table}

\section{Qualitative Results}
\label{sec:qualitative}

\begin{figure*}[t]
    \centering
    \includegraphics[width=\textwidth]{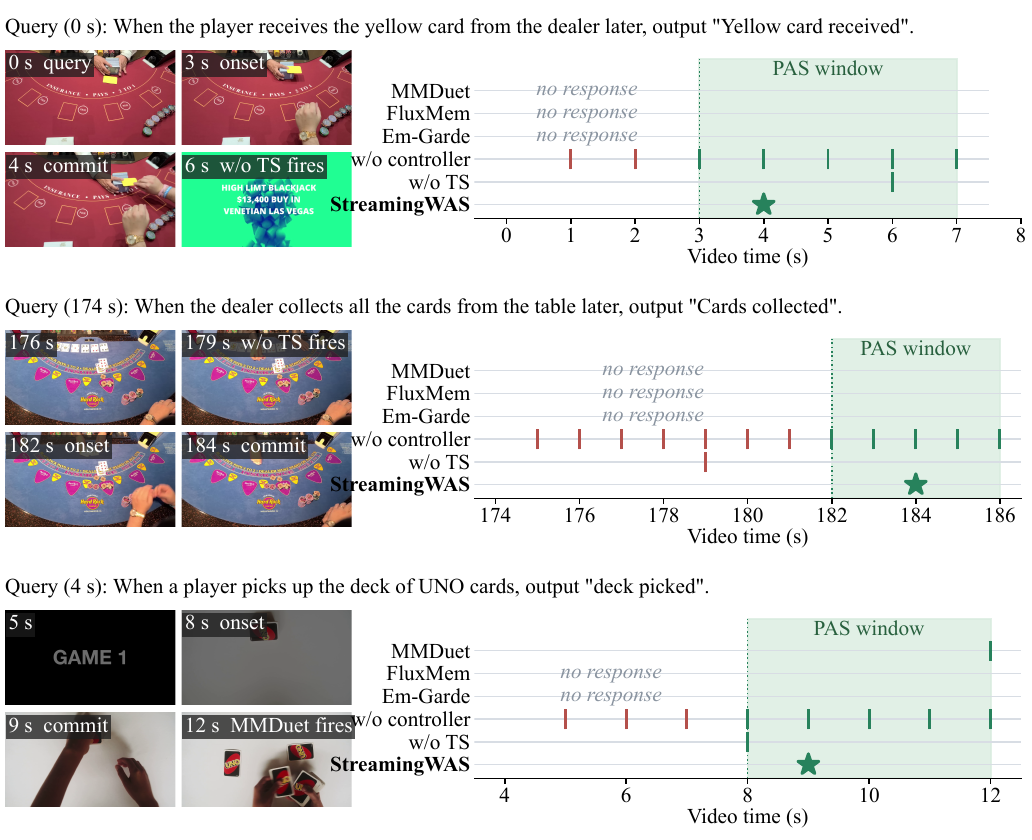}
    \caption{\textbf{Recorded StreamingBench-PO episodes.}
    Each row is one episode: the query and its time, four decoded frames, and the responses of every system within the episode (green inside the PAS window, red outside).
    StreamingWAS commits once, one to two seconds after the onset, in all three episodes; responses outside the plotted range are not shown.}
    \label{fig:qual_po}
\end{figure*}

\begin{figure*}[t]
    \centering
    \includegraphics[width=\textwidth]{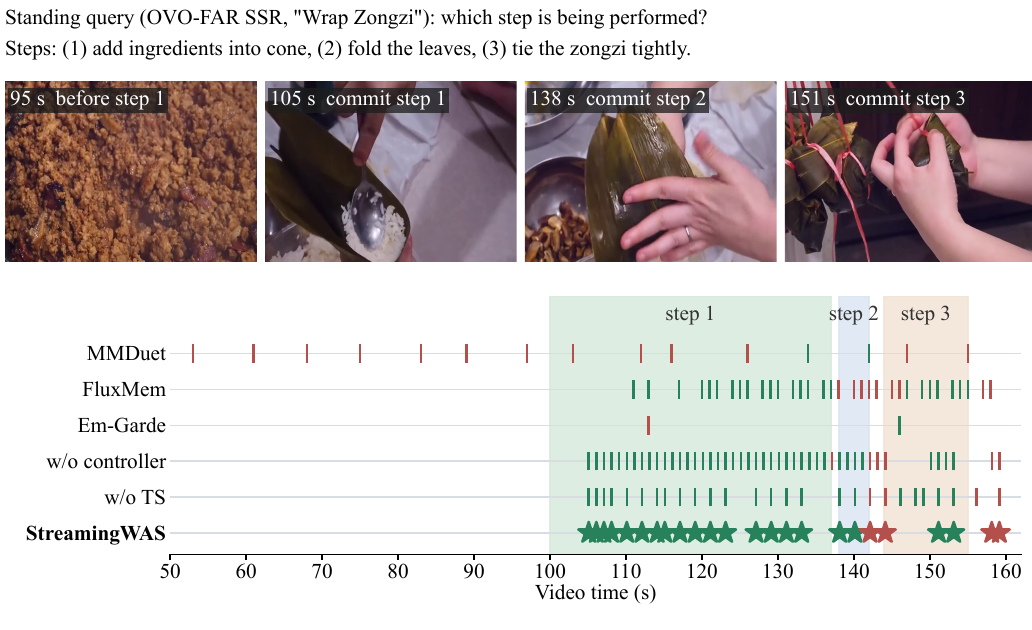}
    \caption{\textbf{A multi-event OVO-FAR SSR query.}
    The three shaded bands are the evidence windows of the three steps; each mark is a response with a predicted step, green when the step is correct and inside its window, red otherwise.
    StreamingWAS commits step~1 at 105\,s, step~2 at 138\,s, and step~3 at 151\,s; gate activations that answered no step are not drawn.}
    \label{fig:qual_ssr}
\end{figure*}

Figures~\ref{fig:qual_po} and~\ref{fig:qual_ssr} show recorded episodes beyond the case study in the main paper, drawn with the same conventions: the four frames are decoded at the labeled seconds, the timeline marks every recorded response of every system within the plotted range, green marks fall inside an evidence window with the correct key and red marks do not, and the green band is the PAS window of the event.

\paragraph{Single-answer episodes.}
Figure~\ref{fig:qual_po} shows three StreamingBench-PO episodes whose events are defined by actions rather than on-screen text: a dealer handing a card to a player, a dealer clearing the table, and a player picking up a deck.
In all three, StreamingWAS commits exactly once, one to two seconds after the annotated onset, at the moment the action completes.
Without temporal selection, the commitment moves: in the first episode it lands on a title card that interrupts the clip, and in the second it comes three seconds before the cards are collected, because every frame reaches the gate and the state change accumulates before the event.
Without the controller, the model answers every second, producing premature responses before the onset and redundant ones inside the window.
MMDuet responds inside the window only in the third episode, at its last second, and FluxMem and Em-Garde never respond within these episodes.

\paragraph{A multi-event query.}
Figure~\ref{fig:qual_ssr} shows an OVO-FAR SSR video in which the standing query asks which of three procedural steps is being performed, so the model must commit repeatedly and update its answer as the steps change.
StreamingWAS first answers step~1 five seconds after that step begins and keeps confirming it while the filling continues, switches to step~2 at the second it starts, and to step~3 seven seconds after its onset; its only mistimed responses repeat a step for a few seconds after its window has closed.
FluxMem keeps answering step~1 for the whole video, MMDuet alternates between steps with two responses inside their windows, and Em-Garde answers twice in this span, once with the wrong step and once correctly during step~3.
Without the controller, the model responds at nearly every admitted frame; without temporal selection, it behaves similarly here but evaluates the gate 77 times instead of 59.
Gate activations that answered no step are not drawn; they earn no credit.

\section{PAS Parameters and Diagnostics}
\label{sec:pas_details}
This section completes the definition of PAS in Sec.~\ref{sec:pas} with the answer-key adapters, the timing parameters, and the diagnostic counts.

\paragraph{Response attribution and answer keys.}
The committed response scored by PAS@1 is the first response overall on PO, where each episode expects a single answer, and the first response with the correct key on FAR, where a standing query legitimately receives several answers as events unfold; on FAR, earlier nonmatching answers therefore do not invalidate a later matching response.
In SSR, keys are predicted step indices, so a response matches an event only if it names the correct step.
The REC and CRR adapters assign a shared activity key to every trigger, and the PO adapter assigns a single output-event key; these settings evaluate trigger timing rather than independently verifying free-form answer content.
A matching trigger can contribute to multiple windows sharing its key, so attribution is not one-to-one across repeated events.
An empty evaluation set scores zero, and FAR macro results average the three separately scored subtasks.

\paragraph{Timing parameters.}
PAS complements timing-aware protocols such as PAUC, IPIBench, and StreamReady~\cite{wang2025proactivevideoqa,li2026ipibench,azad2026streamready}.
The task-level scale $\tau_D$ is the upper median of positive evidence-window durations, or one second if none exist.
PO uses $[t_{\mathrm{gt}},t_{\mathrm{gt}}+4]$, where $t_{\mathrm{gt}}$ is the annotated event onset in seconds; this differs from its original symmetric timing tolerance.
These annotations enter scoring, not the controller.

\paragraph{Diagnostics.}
Let $n_e^{\mathrm{in}}$ count matching responses within event $e$'s evidence window.
OOB counts matching-key triggers outside every corresponding window, divided by the event count; OVER averages $\max(0,n_e^{\mathrm{in}}-1)$ over events.
Total triggers include invalid or abstaining keys, which receive no event credit and break silence on hold items.
Token cost and decoder prefill latency are reported separately; the Proactive Monitoring (PM) task in IPIBench retains its official metrics rather than PAS.

\section{Experimental Setup Details}
\label{sec:setup_details}

\paragraph{Evaluation splits.}
We evaluate long-horizon multi-event answering on \textbf{OVO-Bench FAR} (SSR, REC, and CRR)~\cite{niu2025ovobench}, short-window single-answer output on \textbf{StreamingBench-PO}~\cite{lin2024streamingbench}, and sustained monitoring on \textbf{IPIBench-PM}~\cite{li2026ipibench}.
Our FAR protocol contains 522 QA pairs; the recorded runs comprise 42 SSR videos with 629 probes, 82 REC instances, and 48 CRR instances.
These counts describe different evaluation units and are not additive.
PO uses the fixed 50-item proactive split, and PM uses the benchmark's proactive-monitoring split.

\paragraph{Backbones and baselines.}
StreamingWAS uses frozen \textbf{Qwen2.5-VL-7B-Instruct}~\cite{bai2025qwen25vl} by default.
We assess backbone transfer with \textbf{Qwen3-VL-8B}~\cite{bai2025qwen3vl} and \textbf{InternVL3-8B}~\cite{zhu2025internvl3}, without task-specific training or threshold tuning.
FAR and PO comparisons include MMDuet~\cite{wang2025mmduet}, FluxMem~\cite{xie2026fluxmem}, and Em-Garde~\cite{zheng2026emgarde}, using their native backbones and streaming mechanisms in our evaluation harness.
For PM, entries marked $\dagger$ are taken from Table~2 of IPIBench~\cite{li2026ipibench}, including Dispider~\cite{qian2025dispider}.
Dense same-backbone baselines and oracle-timed zero-shot references are identified separately.

\paragraph{Execution protocol.}
All benchmarks stream causally at 1 FPS with the relevance--change controller of Sec.~\ref{sec:gate} and the same thresholds; no task-specific tuning is applied.
FAR feeds each probe its causal video prefix and keeps the query active across events.
PO evaluates each query over the benchmark-defined episode $[t_q+1,t_{\mathrm{gt}}+4]$ and retires it after the first commitment; ground-truth timing delimits the episode but is not an input to the gate.
For PM, the official evaluator requires the first proactive trigger to lie within $\pm1$ second of its target; repeated-proactiveness examples require all specified triggers to be correct~\cite{li2026ipibench}.
Decoding is greedy, and the experiments use 8$\times$A100-40GB GPUs.

\paragraph{Metrics and cost.}
We report PAS@1 and PAS@m (Sec.~\ref{sec:pas}), OOB, OVER, emitted triggers, and visual-plus-text input tokens.
PAS@1 scores the first matching response per event on FAR and the first response overall on PO; REC/CRR and PO use trigger-only answer keys.
PM uses official PT (Proactive Timing), PU (Proactive Understanding), RP (Repeated Proactiveness), and $\mathrm{PM.Avg}=(\mathrm{PT}+\mathrm{PU}+\mathrm{RP})/3$~\cite{li2026ipibench}.
Answers are generated only on gate activations; input tokens are totals over each recorded episode.
Instrumentation also records frame rejection, tokens per response, and standardized decoder prefill latency.
The prefill calibration ranges from approximately 38\,ms at 256 tokens to 329\,ms at 4096 tokens; it does not measure end-to-end event-detection delay.

\end{document}